\documentclass{article}
\PassOptionsToPackage{numbers,sort&compress}{natbib}
\usepackage[preprint]{neurips_2026}
\usepackage[utf8]{inputenc}
\usepackage[T1]{fontenc}
\usepackage{amsmath}
\usepackage{amssymb}
\usepackage{array}
\usepackage{booktabs}
\usepackage{graphicx}
\usepackage{microtype}
\usepackage[hidelinks]{hyperref}
\usepackage{url}
\hypersetup{pdftitle={Do Wide Neural Networks Prefer the Same Training Data?},pdfauthor={Fan Zhou}}
\title{Do Wide Neural Networks Prefer\\the Same Training Data?}
\author{Fan Zhou\\Google LLC\\\texttt{fanzhou@google.com}}
\begin{document}
\raggedbottom
\maketitle

\begin{abstract}
We study how neural-network width affects which training datasets perform
better. Our main experiments compare equal-size, class-matched random subsets
of Fashion-MNIST, Covertype, and CIFAR-10 drawn from a common training pool
for each task. Across dense, convolutional, and transformer architectures,
models exhibit approximately stable dataset preferences at large widths, with
noisier estimates for transformers. The same pattern holds for ResNet-18
trained with data augmentation on CIFAR-10. After averaging over training
runs, wide models agree on which subsets increase confidence in the correct
label for individual test examples. Among random Fashion-MNIST and Covertype
subsets, architecture changes disrupt dataset rankings most on average and
width changes among already-wide models disrupt them least. Optimizer
changes disrupt rankings more than local hyperparameter changes on
Covertype; the two have similar effects on Fashion-MNIST.
Across 20 fixed pruned subsets per task, changing
between wide models of the same architecture preserves most accuracy
preferences, yet two subsets can each outperform all 100 random draws and
still reverse order when width, architecture, or optimizer changes.
Variance decompositions over training runs and disjoint evaluation blocks
quantify how reliably these rankings can be measured. Together, the results
show that dataset preferences stabilize across large widths within a fixed
training procedure while remaining sensitive to training recipe and data
construction.
\end{abstract}

\section{Introduction}
\label{sec:introduction}
Neural scaling laws describe how expected predictive loss improves with
model size and training-data volume
\citep{hestness2017,kaplan2020,hoffmann2022}.
We ask a complementary question about \emph{dataset preference}:
when two training datasets have the same size, does increasing model
width preserve which one performs better?

\begin{figure}[t]
\centering
\includegraphics[width=\linewidth]{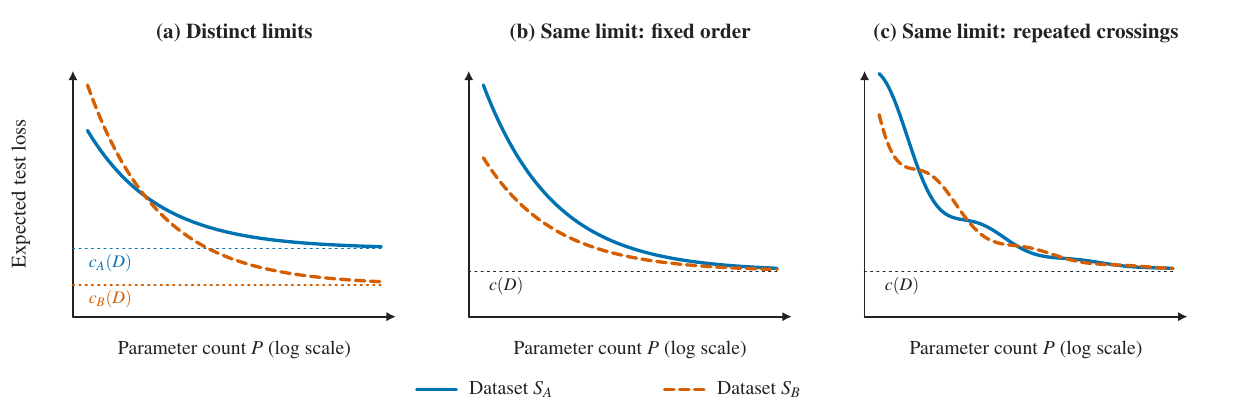}
\caption{Schematic expected test losses for training sets $S_A$ and $S_B$
of the same size $D$. Dotted lines mark their limits as parameter count
$P$ grows. Distinct limits $c_A(D)$ and $c_B(D)$ imply eventual ordering.
A shared limit $c(D)$ permits persistent ordering or repeated crossings.}
\label{fig:scaling-ordering}
\end{figure}

An average learning curve does not determine dataset ordering.
Dataset-specific loss curves can approach distinct asymptotic limits,
or share a limit while maintaining or repeatedly exchanging their order
(Figure~\ref{fig:scaling-ordering}). Stable dataset preferences would point
to a regularity beyond average loss scaling. We investigate this question
through controlled finite-width comparisons.

This question also carries a direct practical consequence: inexpensive
models can select training data for larger models only when their
preferences align \citep{coleman2020,engstrom2024}. Prior work reports
substantial cross-scale transfer of data effects and dataset rankings
\citep{khaddaj2025}, while also showing that hyperparameter changes can
reverse those rankings \citep{wang2026}. We extend these observations by
examining how agreement emerges as width grows, how width sensitivity
compares with changes to the training procedure, and how accurately
agreement can be measured in the presence of seed noise and finite test
sets. Evaluating every model on shared candidate subsets lets us test
which interventions preserve or disrupt dataset ordering.

We begin with randomly sampled subsets of 2,500 examples drawn from a
common training pool on Fashion-MNIST, Covertype, and CIFAR-10, fixing
size and class composition so candidates differ only in which examples
they contain. Across each width sweep, we retrain dense, convolutional,
and transformer models under maximal-update parametrization ($\mu$P)
with independent training replicates, using CIFAR-10 ResNet-18 with data
augmentation as a complementary regime. We measure both aggregate scores
and predictions on individual test examples, and we separate training
randomness from evaluation-sample uncertainty. Exploratory training-size
sweeps appear in Appendix~\ref{app:sample-size}, and
Figure~\ref{fig:proxy-panels} summarizes subset trajectories, cross-width
agreement, and variance sources.

\begin{figure}[t]
\centering
\includegraphics[width=\linewidth]{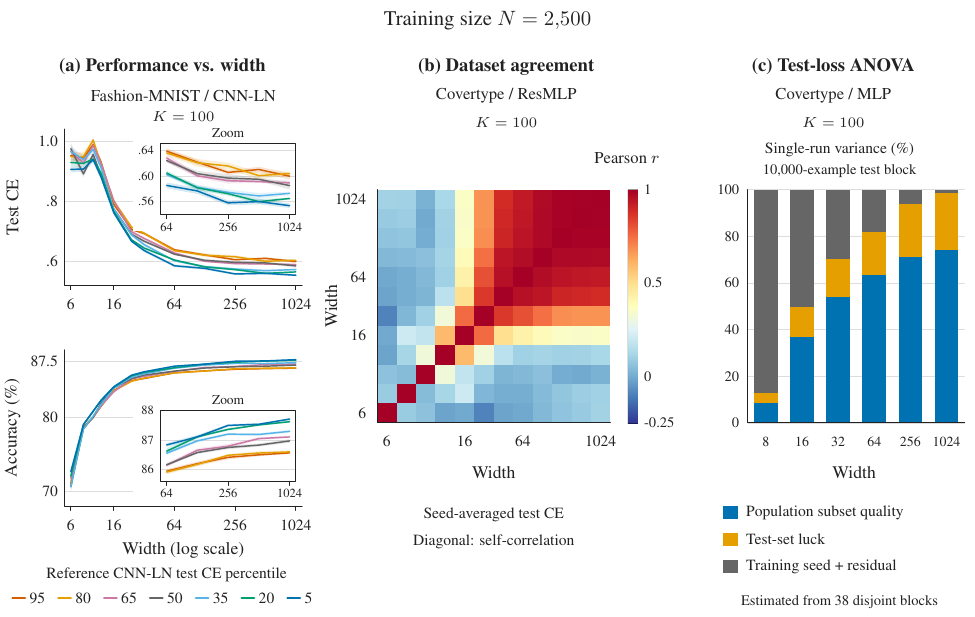}
\caption{Empirical overview of dataset preference and measurement noise
($K=100$ candidate training subsets, $N=2,500$).
(a) Fashion-MNIST CNN-LN test cross-entropy (CE) and accuracy versus
log width for seven subsets selected at the indicated CE percentiles
of an independent width-1024 CNN-LN reference. All plotted means use
the primary CNN-LN seeds; a lower reference percentile means lower CE.
Bands show $\pm1$ standard error (SE) across training seeds. Insets show
widths 64--1024.
(b) Covertype ResMLP raw Pearson correlations of seed-averaged subset
CE across all twelve widths, with unit self-correlations on the diagonal.
(c) Covertype MLP test-CE analysis of variance (ANOVA) at six widths,
partitioning variance into population subset quality, subset-specific
test-set luck, and training randomness (seed plus seed $\times$ block
residual). Shares describe one trained model evaluated on a single
10,000-example test block, estimated from 38 disjoint blocks after
removing common block difficulty (Section~\ref{sec:eval-noise});
full-test reliabilities appear in Table~\ref{tab:eval-components}.}
\label{fig:proxy-panels}
\end{figure}

Our central finding is that dataset preferences stabilize across large
widths, most cleanly in dense and convolutional models
(Section~\ref{sec:width}). This stability reaches individual test
examples: after averaging over training runs, a subset that raises one
wide model's confidence in the true label for a given input tends to do
the same at larger widths of the same architecture
(Section~\ref{sec:pointwise}). Practically, moderately wide proxies on
Fashion-MNIST and Covertype select subsets by validation loss that achieve
similar gains on the test set to subsets selected at width 1024
(Section~\ref{sec:selection-utility}).

Comparing width against other procedural changes on Fashion-MNIST and
Covertype reveals a clear sensitivity hierarchy
(Section~\ref{sec:procedure-comparison}). Among random candidates,
architecture changes disrupt dataset rankings most on average, and width
changes among already-wide models disrupt them least. Covertype also
resolves the ordering of the two middle interventions: optimizer changes
are more disruptive than local hyperparameter perturbations. Width stability
therefore coexists with strong dependence on the learning procedure and
evaluation metric.

We also track 20 deliberately constructed subsets per task on
Fashion-MNIST and Covertype across widths and training recipes
(Section~\ref{sec:fashion-pruning}). Measuring both how many random draws
each subset beats and whether pairs retain their relative order shows
that two constructions can each outperform all 100 random draws while
still reversing order when width, architecture, or optimizer changes.
Finally, variance decompositions separate genuine preference differences
from training-seed noise and finite test-sample luck
(Section~\ref{sec:eval-noise}), grounding width stability as a concrete
empirical constraint on how learning systems depend on training data.

\section{Related Work}
\label{sec:related}
\paragraph{Proxy selection and transfer across scales.}
Selection via Proxy uses inexpensive models for active learning and
core-set selection \citep{coleman2020}, while DsDm formulates dataset
selection relative to target tasks and a learning algorithm
\citep{engstrom2024}. DataDecide evaluates how small-scale language-model
experiments predict preferred pretraining datasets at larger scales
\citep{magnusson2025}. Most closely related to our work, \citet{khaddaj2025}
study cross-scale agreement of data-induced model behavior and its implications
for attribution and selection, including width-varying ResNets and
seed-averaged margins under training-data removals.
Our study pairs width-dependent agreement with sensitivity to
training-procedure changes on shared equal-size candidates, separating
seed repeatability from finite test-set variation.

\paragraph{Conditional and intrinsic data quality.}
Pruning and mixture optimization demonstrate the value of changing data
composition \citep{paul2021,sorscher2022,xie2023doremi}.
\citet{goyal2024} show that preferred filtering depends on compute and
repetition, a quality--quantity tradeoff distinct from our fixed-size
comparisons. \citet{couch2025} find strong but imperfect cross-architecture
agreement on size- and class-balance-controlled MNIST subsets, pointing to
both an intrinsic quality component and architecture-dependent structure.
Whereas their designed subsets broaden the performance range, our primary
candidates are random draws supplemented by 20 fixed pruned subsets per task.
\citet{wang2026} document hyperparameter-induced ranking reversals, propose
reduced-learning-rate proxies for performance after dataset-specific
tuning, and analyze width-dependent ranking preservation in random-feature
models. Here we hold the training procedure fixed across candidates and
measure sensitivity to hyperparameter, optimizer, and architecture changes
directly against sensitivity to width.

\paragraph{Datamodels and training-data dependence.}
Datamodels predict an individual test response from training-subset
membership \citep{ilyas2022}, and TRAK scales training-data attribution
\citep{park2023}. ModelDiff compares learning algorithms through their
dependence on training data, including changes in augmentation,
pretraining, and SGD hyperparameters \citep{shah2023}.
We measure cross-width agreement of complete-subset scores and centered
input-level responses directly by retraining on shared candidates,
bypassing attribution surrogates.

\paragraph{Prediction consistency across widths.}
\citet{lee2020finite} compare finite networks with their infinite-width
Gaussian-process and neural-tangent-kernel counterparts, finding
architecture-dependent performance gaps, nonmonotone width effects, and
departures from kernel predictions under large learning rates or weight
decay. These departures show why the training procedure must be part of
any width comparison, while leaving open whether dataset rankings
themselves stabilize.
\citet{vyas2023} observe consistent losses and pointwise predictions in
feature-learning networks at large widths under maximal-update
parametrization ($\mu$P) \citep{yang2021,yang2022}, especially early in
online training; agreement persists across CIFAR-5m training while harder
tasks and longer horizons show finite-width deviations, and ensembling
narrow networks does not eliminate finite-width bias.
We test whether changing finite, repeatedly seen training subsets induces
matching score and centered-margin shifts across widths, averaging
individual-model scores across seeds.

\paragraph{Variance and evaluation uncertainty.}
Prior work decomposes data-sampling and initialization variance and their
interactions \citep{adlam2020}, examines broader procedural variability
\citep{bouthillier2021}, and documents optimizer-dependent generalization
\citep{wilson2017}. We separate training-seed repeatability from shared
test-sample effects via crossed Covertype test blocks and disjoint
CIFAR-10 evaluation splits.

\section{Experimental Setup}
\label{sec:setup}
\paragraph{Controlled width studies.}
At every width we train on the same candidate subsets ($N=2,500$) and
score each run at the end of training. On Fashion-MNIST and Covertype,
the width-1024 reference uses additional models trained from scratch
on those subsets with fresh seeds. On CIFAR-10 the reference uses the
width-1024 runs from the sweep itself (Appendix~\ref{app:protocol}).

Fashion-MNIST \citep{xiao2017} draws $K=100$ class-stratified subsets of
2,500 images from a 50,000-image pool, with 10,000 separate validation
images and the official 10,000-image test set. A multilayer perceptron
and a convolutional network, both with layer normalization (MLP-LN and
CNN-LN), and a vision transformer (ViT)
span twelve widths $\{6,8,10,12,16,24,32,64,128,256,512,1024\}$ with
10--28 seeds per candidate and width.
Separate pilot subsets select an 80-epoch $\mu$P AdamW recipe (base width
64). We keep ordinary cross-entropy (CE), validation-temperature-calibrated
CE \citep{guo2017}, and accuracy separate; validation images never enter
test scores (Appendix~\ref{app:fashion}).

Covertype \citep{blackard1998} draws $K=100$ class-stratified subsets of
2,500 examples from a 181,012-example pool, with 20,000 validation
examples and 380,000 test examples. A multilayer perceptron (MLP), a
residual MLP (ResMLP), and a feature-tokenizer transformer (FT-Transformer)
\citep{gorishniy2021} span the same twelve widths under a 120-epoch
$\mu$P AdamW recipe (base width 64) with validation-selected learning
rate and weight decay and 8--24 seeds per candidate and width.
Covertype metrics are ordinary CE, accuracy, and
class-balanced accuracy (the unweighted mean of per-class accuracies).
Because these primary models are strongly
regularized (width-256 pilot training accuracies are 80--84\%), they
operate well below interpolation.

Alongside the random draws, both Fashion-MNIST and Covertype evaluate 20
fixed pruned subsets of 2,500 examples (retaining 5\% of the Fashion-MNIST
pool and 1.38\% of the Covertype pool). Nineteen constructions per task
preserve the class counts of the random draws, while one selects the
hardest examples across classes. We retrain models from scratch on these
same fixed subsets as width, architecture, optimizer, or hyperparameters
vary.

The CIFAR-10 study \citep{krizhevsky2009} uses a 45,000-image training
pool, 5,000 validation images, and the official 10,000-image test set.
ResNet-18 uses BatchNorm, random crops and flips, and Nesterov SGD under
a shared, validation-checked $\mu$P recipe with base width 16
\citep{yang2021,yang2022}. The sweep covers $K=48$ balanced candidates of
$N=2,500$ images, six seeds per candidate and width, and seven widths
$\{8,16,32,64,256,512,1024\}$ (2,016 models trained for 7,800 updates
each), with width 1024 as the reference endpoint. We report ordinary CE
and accuracy, with validation-temperature-calibrated CE as a separate
comparison (Appendix~\ref{app:cifar}).

\paragraph{Quality, agreement, and uncertainty.}
For configuration $c$, candidate $S_k$, training randomness $\xi_j$, and
held-out set $T$, we define seed-averaged subset quality as
\begin{equation}
 \widehat Q_c(S_k;T)=\frac{1}{J_c}\sum_{j=1}^{J_c}
 q\bigl(f_c(\cdot;S_k,\xi_j),T\bigr),
 \label{eq:quality}
\end{equation}
where $f_c$ is the model trained on $S_k$ with configuration $c$ and seed
$\xi_j$, $J_c$ is the number of runs per candidate, and $q$ is accuracy or
negative loss, so larger values are better.
Equation~\ref{eq:quality} averages individual-model scores across runs
(as opposed to ensembling predictions); correlating losses is identical
to correlating negative losses. Accuracy equals one minus mean $0$--$1$
loss, while CE also depends on the probability assigned to the true class.

Our primary agreement summary is Pearson correlation across candidates,
supplemented by Spearman and Kendall rank correlations, pairwise reversal
rates, and top-ten selection overlap to capture ranking stability near
ties. One-way seed reliability $R_c$ estimates the repeatability of
candidate-mean scores: low agreement paired with low reliability is
ambiguous, whereas low agreement paired with high reliability indicates
a reproducible shift in expected preference. To gauge latent agreement
adjusted for finite-seed noise, we divide the observed Pearson correlation
$r$ by $\sqrt{R_c R_{c'}}$, where $R_c$ and $R_{c'}$ are the two
configurations' reliabilities. On Fashion-MNIST and Covertype we report
this correction when both reliabilities are at least $0.5$. On CIFAR-10
we clip it to $[-1,1]$. Because disattenuation
remains a plug-in estimate conditional on the test set, we separately
check shared test-sample effects via disjoint evaluation splits. Exact
definitions for bootstrap standard errors, Fisher intervals, and
disattenuated estimates appear in Appendix~\ref{app:uncertainty}.

\section{Dataset Rankings Across Model Width}
\label{sec:width}

\subsection{Wide models agree within a training procedure}
\begin{figure}[tbp]
\centering
\includegraphics[width=\linewidth]{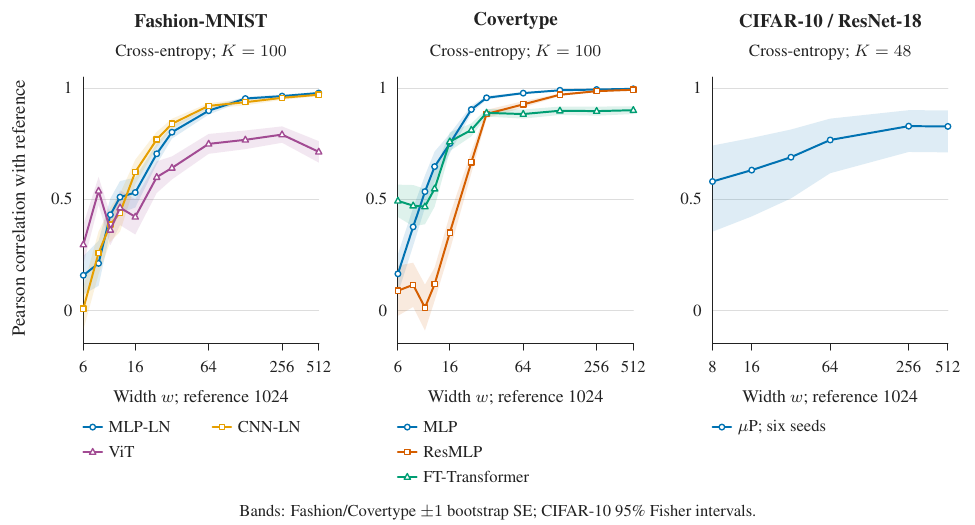}
\caption{Raw Pearson agreement with a wide reference across controlled
width sweeps (ordinary CE). Fashion-MNIST and Covertype use
$K=100,N=2,500$ subsets, independent width-1024 seed groups, and shaded
$\pm1$ candidate-bootstrap SE bands across twelve widths. CIFAR-10 uses
$K=48,N=2,500$ subsets across widths 8--1024 with six seeds per width
and shaded 95\% Fisher intervals. Reference-width self-correlations are
omitted, and training protocols and horizontal ranges differ by task.}
\label{fig:width}
\end{figure}

Across all three tasks, dataset agreement is substantially stronger among
wide models than at the narrowest widths (Figure~\ref{fig:width},
Table~\ref{tab:wide-agreement}). On Fashion-MNIST, MLP-LN and CNN-LN reach
ordinary CE correlations $r(256,1024)=0.9644$ and $0.9566$ against
independent-seed references (Spearman $\rho=0.9620$ and $0.9482$).
ViT reaches $r=0.7913$ at width 256 and dips to $0.7136$ at width 512
despite sweep reliabilities of $0.8295$ and $0.8318$. Correcting the
width-512 correlation for its seed reliability and that of the independent
width-1024 reference ($0.8445$) gives $0.8514$. Two independent
width-1024 seed groups correlate at $0.8263$. Temperature calibration yields
the same pattern (Appendix~\ref{app:fashion}): wide agreement is sharpest
in dense and convolutional models, while ViT is noisier and nonmonotone.

On Covertype, MLP and ResMLP achieve $r(256,1024)=0.9940$ and $0.9866$
on ordinary CE (Spearman $\rho=0.9908$ and $0.9872$). FT-Transformer
shows lower raw agreement ($r=0.8969$, $\rho=0.8854$) alongside lower
width-1024 sweep reliability ($R=0.8874$). Its independent same-width CE
repeatability is $0.8872$, compared with $0.9984$ and $0.9941$ for MLP
and ResMLP, placing its cross-width agreement right near its seed-noise
ceiling.

\begin{table}[tbp]
\centering\small
\setlength{\tabcolsep}{4pt}
\caption{Supervised wide-model comparisons. Fashion-MNIST and Covertype entries are
Pearson $r$ (candidate-bootstrap SE). CIFAR-10 gives $r$ [95\% Fisher
interval] across 48 candidates with six seeds per width.
All CE entries use ordinary, uncalibrated cross-entropy.}
\label{tab:wide-agreement}
\begin{tabular}{lll ll}
\toprule
Task ($N=2,500$) & Model & Width pair & CE & Accuracy\\
\midrule
Fashion-MNIST & MLP-LN & 256/1024 & .9644 (.0070) & .9491 (.0091)\\
 & CNN-LN & 256/1024 & .9566 (.0094) & .9702 (.0056)\\
 & ViT & 256/1024 & .7913 (.0367) & .8637 (.0267)\\
Covertype & MLP & 256/1024 & .9940 (.0012) & .9912 (.0017)\\
 & ResMLP & 256/1024 & .9866 (.0024) & .9836 (.0031)\\
 & FT-Transformer & 256/1024 & .8969 (.0199) & .8936 (.0307)\\
CIFAR-10 & ResNet-18 & 256/1024 & .8292 [.71,.90] & .9084 [.84,.95]\\
 & & 512/1024 & .8281 [.71,.90] & .9041 [.83,.95]\\
\bottomrule
\end{tabular}
\end{table}

CIFAR-10 ResNet-18 also exhibits strong wide-width agreement, with clear
sensitivity to the scoring metric. Against width 1024, ordinary CE
correlations at widths 64, 256, and 512 are $0.7670$, $0.8292$, and
$0.8281$, while accuracy correlations reach $0.8913$, $0.9084$, and
$0.9041$. At width 256, Spearman correlations are $0.8157$ for ordinary
CE and $0.8622$ for accuracy. Validation temperature calibration raises
width-256 CE agreement to $r=0.9443$ (Appendix~\ref{app:cifar}).
Disattenuated ordinary CE estimates reach $0.9221$ at width 64 and clip
at $1.0$ for widths 256 and 512, indicating that cross-width disagreement
is small relative to six-seed variance. Section~\ref{sec:eval-noise}
separately tests shared test-sample effects via disjoint evaluation.

Mean CIFAR-10 test accuracy climbs steadily from 72.23\% at width 8 to
78.67\% at width 1024, with within-subset seed SD of 0.30--0.35
percentage points at widths 64--1024. Six-seed reliability at width 1024
is $0.9092$ for accuracy, $0.8053$ for ordinary CE, and $0.9299$ for
calibrated CE. Predictive performance, score repeatability, and
cross-width agreement therefore behave distinctly: test accuracy keeps
improving with width even after dataset agreement plateaus.

\subsection{The onset of agreement depends on the training setting}
\label{sec:narrow}
Low cross-width correlation reflects a genuine narrow--wide mismatch
only when candidate scores are themselves reliable. On Covertype,
ResMLP's class-balanced accuracy correlations at widths 8, 10, 12, and
16 against width 1024 are $0.085$, $-0.005$, $0.007$, and $0.134$
despite high reliabilities of $0.911$--$0.969$; ordinary accuracy at
width 12 similarly shows $r=0.175$ at $R=0.729$. By contrast, its
near-zero CE correlation at width 10 has reliability only $0.023$,
leaving noise and preference reversal indistinguishable.

In other settings, narrow models align surprisingly early. Covertype MLP
already reaches CE correlation $0.751$ at width 16 under the primary
$\mu$P recipe. Switching to standard parametrization with per-width
tuned learning rate and weight decay raises MLP's width-16 CE agreement
to $0.884$ and brings FT-Transformer to $0.791$ and $0.806$ at widths 6
and 8, showing that narrow-width alignment depends jointly on
parametrization and hyperparameters.

CIFAR-10 likewise shows informative narrow models: ordinary CE
correlations against width 1024 are $0.5801$, $0.6313$, and $0.6894$ at
widths 8, 16, and 32, and accuracy correlations are $0.6858$, $0.7980$,
and $0.8416$ (seed-corrected: $0.7758$, $0.9090$, and $0.9269$). Width 8
(176,402 parameters, 72.23\% accuracy) and width 16 (701,466 parameters,
74.74\% accuracy) already carry substantial signal about width-1024
preferences, with agreement rising gradually across overlapping
moderate-width Fisher intervals.

Fashion-MNIST shows a more gradual, nonuniform transition. At width 6,
ordinary CE correlations for MLP-LN, CNN-LN, and ViT are $0.158$,
$0.008$, and $0.297$, where low seed reliability limits interpretation.
By width 16 they reach $0.531$, $0.623$, and $0.421$ (and $0.608$,
$0.715$, and $0.659$ for accuracy). Validation-tuned
standard-parametrization controls at width 16 yield similar moderate CE
agreement ($0.555$, $0.570$, and $0.524$), still well below the
wide-model plateau, while tuned CNN-LN at width 6 exhibits a clear
reliable mismatch ($r=0.247$, $R=0.583$). The width at which
agreement emerges thus varies substantially with architecture, metric,
parametrization, and tuning.

\subsection{Wide proxies retain the measured selection gain}
\label{sec:selection-utility}
For each architecture, we select ten of the 100 random candidates by
their lowest seed-averaged \emph{validation} CE at a proxy width. We
then evaluate those ten on the test set with independent width-1024
training seeds. The width-1024 selector uses the same validation rule
and improves test CE over the 100-candidate mean by $0.0099$--$0.0235$
nats (Table~\ref{tab:selection-utility}). Selecting at width 256 changes
mean test CE by less than $0.002$ nats in either direction across the six
comparisons, retaining $94.4$--$112.8\%$ of the measured gain.

\begin{table}[tbp]
\centering\small
\setlength{\tabcolsep}{4pt}
\caption{Test CE of validation-selected subsets, evaluated with independent
width-1024 seeds. Gain is the improvement of the width-1024 selector over
the candidate mean. $D_w$ is the excess test CE of the width-$w$ selection
over the width-1024 selection (negative favors the proxy). Gain and $D_w$
are in $10^{-3}$ nats, with paired candidate-bootstrap SEs in parentheses.
The last column gives the percentage of the width-1024 gain retained.}
\label{tab:selection-utility}
\begin{tabular}{llrrrr}
\toprule
Dataset & Model & Gain at 1024 & $D_8$ & $D_{256}$ & Retained at 256\\
\midrule
Fashion-MNIST & MLP-LN & 23.5 (4.5) & 10.6 (6.6) & 1.3 (2.2) & 94.4\%\\
 & CNN-LN & 18.7 (3.7) & 12.3 (5.5) & 0.2 (2.1) & 98.7\%\\
 & ViT & 14.9 (4.1) & $-3.0$ (5.7) & $-1.9$ (3.7) & 112.8\%\\
\midrule
Covertype & MLP & 9.9 (0.9) & 6.0 (1.6) & 0.3 (0.2) & 97.0\%\\
 & ResMLP & 14.8 (1.4) & 10.2 (3.6) & $-0.8$ (0.7) & 105.5\%\\
 & FT-Transformer & 10.5 (1.1) & 5.1 (2.3) & $-0.4$ (0.6) & 103.8\%\\
\bottomrule
\end{tabular}
\end{table}

At width 8, five selectors retain $31$--$55\%$ of the wide selector's
gain. The Fashion-MNIST ViT is the exception. Its width-8 selection
scores $0.0030$ nats better than its width-1024 selection, with a paired
SE of $0.0057$ nats. If candidates are selected and scored on the same
test set using independent seeds, its width-8 retained gain falls from
$120.3\%$ to $59.0\%$ (Appendix~\ref{app:selection}). That comparison
measures transfer across training seeds on fixed evaluation examples
(Section~\ref{sec:eval-noise}).

CIFAR-10 offers a complementary accuracy-based selection check. On the
full test set, widths 32, 64, 256, and 512 select the same winner among
the 48 candidates as width 1024, and width 64 recovers the entire top
five. To separate selection from evaluation, we also select on one
5,000-image test half and evaluate on the other, averaging over 200
complementary partitions and both directions. Under this disjoint split,
width-64 regret relative to the evaluation-half optimum is 0.1415
percentage points (versus 1.28 for a random candidate), while width 32
jumps from zero full-test regret to 0.6387 percentage points. Shared
evaluation images can therefore mask proxy selection error, though the
half-test optimum itself remains noisy on a finite split.

\subsection{Constructed subsets change the pattern of transfer}
\label{sec:fashion-pruning}
\begin{figure}[tbp]
\centering
\includegraphics[width=\linewidth]{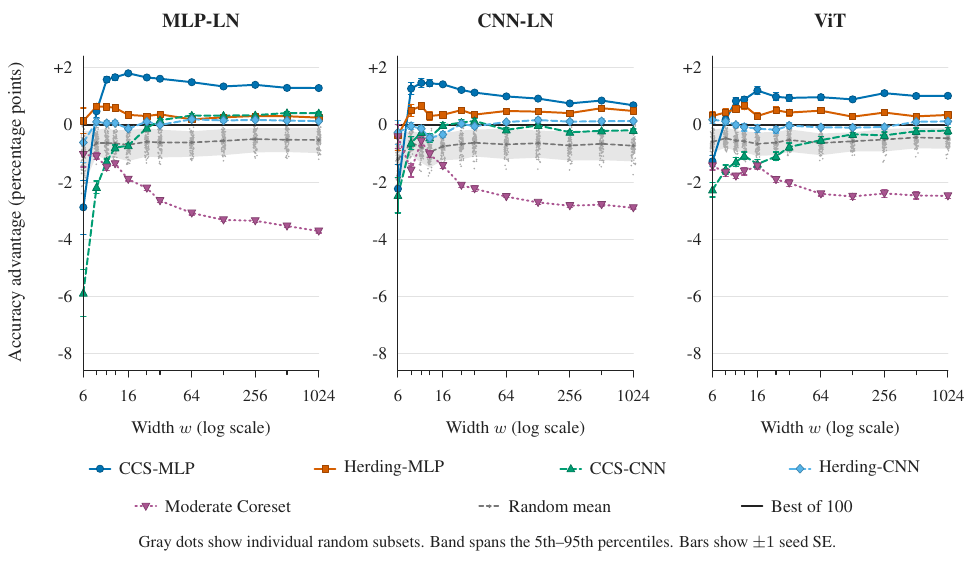}
\caption{Five constructed Fashion-MNIST subsets across target architectures
and widths ($N=2,500$, 250 examples per class). Test accuracy is plotted
relative to the same-width best of 100 random candidate means (zero line)
using the primary seed group. Selecting the maximum favors positive seed
fluctuations; Table~\ref{tab:fashion-pruning-transfer} evaluates the
selected width-1024 baseline on fresh seeds. Colored markers show the five pruned subset
means with $\pm1$ training-seed SE bars (conditional on the displayed
random baseline); small gray dots show individual random means, and the
gray band and dashed line mark their 5th--95th percentiles and mean.
MLP-derived CCS and Herding lie above zero from width 8 onward, whereas
the CNN-derived subsets exhibit target-dependent ordering and a
narrow-width advantage that disappears as width grows.}
\label{fig:fashion-pruning}
\end{figure}

\begin{figure}[tbp]
\centering
\includegraphics[width=\linewidth]{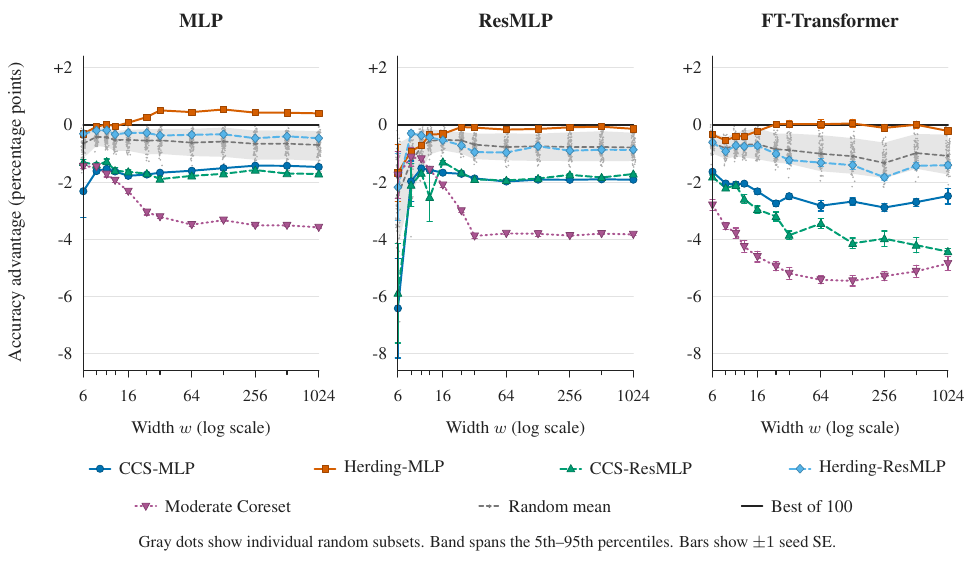}
\caption{Five fixed Covertype subsets ($N=2,500$, class-matched to the
random draws) across widths and target architectures. Colored markers show
mean test accuracy minus the best of 100 random means on the same
architecture, in percentage points, with $\pm1$ training-seed SE bars
conditional on the displayed random maximum. This primary-seed maximum
favors positive seed fluctuations. Gray dots, the dashed line, and the
shaded band show the 100 random means, their average, and their 5th--95th
percentiles. At width 1024, MLP-probe Herding exceeds the random maximum
by 0.40 points on MLP while falling short by 0.14 on ResMLP and 0.21 on
FT-Transformer.}
\label{fig:covertype-pruning}
\end{figure}

Random subsets vary only by sampling noise, so they may not reflect how
deliberately pruned datasets transfer across widths and architectures.
We first illustrate five fixed, class-balanced constructions on
Fashion-MNIST (Figure~\ref{fig:fashion-pruning}). Coverage-centric
coreset selection (CCS) samples across bins of early prediction error
(EL2N), and kernel herding greedily matches the class mean in a learned
feature space \citep{zheng2023ccs,paul2021,chen2010herding}. The suffixes
in CCS-MLP, CCS-CNN, Herding-MLP, and Herding-CNN identify the selection
probe (MLP-LN or CNN-LN).
The fifth subset, Moderate Coreset, selects examples near the median
distance from their class centroid in CNN-LN feature space
\citep{xia2023moderate}. All five retain 5\% of the training pool
(Appendix~\ref{app:fashion-pruning}). Figure~\ref{fig:covertype-pruning}
shows the corresponding constructions using Covertype MLP and ResMLP
probes on the same vertical scale. Appendix~\ref{app:pruned-transfer}
describes the full set of 20 constructions per task.

\paragraph{Width transfer on five illustrated subsets.}
Among wide models, ordering stays stable within each target architecture:
on Fashion-MNIST, CNN-LN and ViT yield the same ordering of all five
subsets at every width from 64 to 1024, and MLP-LN keeps its ordering
fixed from width 128 onward while placing CCS-CNN second where CNN-LN and
ViT place it fourth. Across the narrow-to-wide transition, however,
rankings flip sharply. At width 6, Herding-MLP leads CCS-MLP by $3.02$,
$1.86$, and $1.59$ percentage points on MLP-LN, CNN-LN, and ViT, but
every width from 10 onward reverses that order (with small differences
near widths 8--12 forming a gradual crossover region). CCS-CNN climbs
from beating none of the 100 random subsets on MLP-LN at width 6 to
beating all 100 from width 32 onward. Moderate Coreset moves in the
opposite direction: on CNN-LN it beats 89/100 random subsets at width 6
($72.48\%$ versus a $71.69\%$ random mean), then falls below all 100
from width 24 onward and ends 2.17 percentage points below the random
mean at width 1024. Its absolute accuracy still rises with width, while
its advantage over random sampling disappears.

\paragraph{Architecture transfer and comparison against random draws.}
On Fashion-MNIST, CCS-MLP and Herding-MLP beat the best of 100 random
means from width 8 onward on all three architectures. CCS-CNN beats the
random mean at width 1024 on all three targets, yet exceeds the selected
random winner on fresh training seeds only on MLP-LN
(Table~\ref{tab:fashion-pruning-transfer}). Even two subsets built with
the same CNN probe reverse order across targets: CCS-CNN minus
Herding-CNN shifts from $+0.22$ percentage points on MLP-LN to $-0.29$
on CNN-LN and $-0.48$ on ViT.

Covertype shows similar contrasts across the full set of 20. A CCS
variant that filters out high-error or low-margin examples, then matches
features within difficulty strata (Clean-CCS), beats 44/100 random draws
on ResMLP at width 6 and all 100 at width 1024. Conversely, the random
subset with the highest accuracy on
width-1024 MLP under AdamW still beats the remaining 99 on fresh training
seeds, but beats only 54 on FT-Transformer with momentum SGD and 19 on
width-6 MLP. Two fixed constructions beat all 100 draws in all three
settings. One groups examples by how often a probe switches from correct
to incorrect (Clean-Forgetting). The other matches features derived
from early prediction errors and their corresponding inputs and hidden
activations (adapted GradMatch). At fixed width-1024 MLP, a third subset
constructed by matching tabular inputs without a probe sits 0.81
percentage points above the selected random winner
under AdamW, 0.10 below under momentum SGD, and 1.04 above under Lion
(each random winner selected and re-evaluated on separate training
seeds).

\begin{table}[tbp]
\centering\small
\caption{Percentage of subset pairs whose mean test accuracies change
order, averaged across matched settings in each row. Competitive groups
contain 11 fixed Fashion-MNIST and nine fixed Covertype constructions;
each random group contains 100 draws. Appendix~\ref{app:pruned-transfer}
gives the full 20-construction rates. Fashion-MNIST averages MLP-LN
and CNN-LN, adding ViT for architecture changes (width 1024) and SGD
(width 256). SGD uses Nesterov momentum on Fashion-MNIST and standard
momentum on Covertype. Only Covertype varies batch size.}
\label{tab:pruned-pair-transfer}
\begin{tabular}{lrrrr}
\toprule
 & \multicolumn{2}{c}{Fashion-MNIST} & \multicolumn{2}{c}{Covertype}\\
\cmidrule(lr){2-3}\cmidrule(lr){4-5}
Change & Random & Competitive & Random & Competitive\\
\midrule
Fresh training seeds at 1024 & 6.9 & 5.5 & 6.7 & 6.5\\
Width 256 to 1024 & 8.9 & 4.5 & 8.2 & 6.5\\
Width 64 to 1024 & 12.6 & 16.4 & 12.4 & 5.6\\
Width 6 to 1024 & 44.4 & 50.9 & 41.2 & 32.4\\
Architecture at 1024 & 37.0 & 35.8 & 26.2 & 15.7\\
AdamW to SGD & 15.6 & 9.1 & 21.7 & 13.0\\
AdamW to Lion & --- & --- & 20.2 & 13.9\\
Learning rate or batch size & 9.2 & 7.7 & 14.8 & 13.2\\
Weight decay & 12.1 & 5.9 & 26.0 & 21.8\\
\bottomrule
\end{tabular}
\end{table}

\paragraph{Reversals among subsets beating all random draws.}
Even when two pruned subsets both outperform every random draw, their
relative order can still flip. On Fashion-MNIST under AdamW,
Clean-Forgetting leads a subset selected from six clusters per class
after trimming the extremes of distance to each cluster center
(Sub-Mode Moderate) by 0.62 percentage
points on CNN-LN at width 12, trails by 0.17 at width 1024, and leads by
0.93 on MLP-LN at width 1024, with both subsets beating all 100 random
draws in every setting. Among the nine width-1024 constructions that
outperform all 100 random draws on both MLP-LN and CNN-LN, switching
architecture reverses 15 of 36 pairwise comparisons; on independent
training seeds over the same test images, 13 of those 15 reverse again in
the same direction.

Optimizer and regularization changes cause similar reversals at fixed
architecture and width. On width-1024 Covertype MLP, Clean-Forgetting
leads adapted GradMatch by $0.22\pm0.02$ percentage points under AdamW, trails by
$0.09\pm0.02$ under momentum SGD, and narrows to $0.09\pm0.02$ when AdamW
weight decay is doubled ($\pm 1$ training-seed SE on the difference,
conditional on the two subsets and shared test set), while both subsets
beat all 100 random draws in all three regimes.

\paragraph{Pairwise reversal rates across interventions.}
Table~\ref{tab:pruned-pair-transfer} summarizes pairwise order reversals
for random draws alongside the competitive constructions on each task.
In both groups, scaling width from 256 to 1024 reverses roughly as few
pairs as drawing fresh training seeds, whereas scaling from width 6 to
1024 reverses half of the competitive pairs on Fashion-MNIST and a third
on Covertype. Architecture changes reverse nearly identical shares of
competitive and random pairs on Fashion-MNIST (36\% and 37\%); on
Covertype they reverse 16\% and 26\%, and weight decay disrupts more
competitive pairs than architecture changes.

Validation screening gives a practical use for these rankings. For each
of the six dataset--architecture targets, we ranked the 20 constructions
by validation accuracy at width 32. The top five included the observed
width-1024 test winner in all six targets; the first choice alone won in
three (Table~\ref{tab:pruned-shortlist}).

\section{Shared Pointwise Sensitivity to Training Subsets}
\label{sec:pointwise}
To connect aggregate dataset agreement to predictions on individual test
examples, we track the smooth margin
\[
 m(x,y)=z_y(x)-\log\sum_{c\ne y}\exp z_c(x),
\]
where $z_c(x)$ is the logit for class $c$ and $y$ is the true label.
Let $Y_{k,w,j}(x)$ denote this margin for candidate $k$, width $w$,
and training run $j$. For correlation analyses, we average over $J_w$
runs and subtract the candidate mean at each input and width:
\[
 \overline Y_{k,w}(x)=\frac{1}{J_w}\sum_{j=1}^{J_w}Y_{k,w,j}(x),
 \qquad
 \Delta_{k,w}(x)=\overline Y_{k,w}(x)
 -\frac{1}{K}\sum_{\ell=1}^K\overline Y_{\ell,w}(x).
\]
Pooling $\Delta_{k,w}(x)$ over candidates and inputs (with the probe
weights below) tests whether swapping the training subset shifts
example-level confidence similarly across widths once common input
difficulty and width offsets are removed. Separately, at each input $x$,
we decompose uncentered single-run margins into candidate, width,
interaction, and seed effects:
\begin{equation}
 Y_{k,w,j}(x)=\mu(x)+\alpha_k(x)+\beta_w(x)
 +(\alpha\beta)_{k,w}(x)+\varepsilon_{k,w,j}(x).
 \label{eq:pointwise-anova}
\end{equation}

Fashion-MNIST gives equal weight to 2,000 class-stratified test inputs
across five widths (64--1024) and eight seeds. For MLP-LN, the pooled centered-margin
correlation with width 1024 rises from $0.9428$ at width 64 to $0.9818$
at width 512. After averaging eight seeds, the shared subset component
accounts for 95.84\% and 94.59\% of margin variance for MLP-LN and
CNN-LN, versus 69.07\% for ViT (Table~\ref{tab:pointwise}). On single
runs, however, seed noise accounts for 74.52\% of ViT's margin variance
and 83.36\% of the variance of its per-image error indicator across the
five widths. At width 1024,
its single-run centered-margin repeatability is $0.280$ (versus $0.886$ and
$0.897$ for MLP-LN and CNN-LN, measured by cosine similarity as defined
in Appendix~\ref{app:pointwise-correlations}). Strong seed-averaged subset effects
therefore coexist with highly variable individual runs in ViT.

Covertype evaluates 3,500 stratified probes (500 per class, weighted to
natural class prevalence) over widths 64--1024 and eight seeds, again
yielding a dominant shared subset component after seed averaging
(Table~\ref{tab:pointwise}). MLP's observed eight-seed centered-margin
correlation against width 1024 increases from $0.9780$ at width 64 to
$0.9970$ at width 512; at width 1024, Spearman--Brown split-half
repeatability across two independent four-seed halves is $0.9980$.
Single-run seed noise accounts for 52.91\% of unaveraged margin variance
in FT-Transformer, compared with 7.50\% for MLP and 7.66\% for ResMLP,
with width-1024 centered-margin repeatability of $0.473$ versus $0.984$
and $0.976$. Appendix~\ref{app:pointwise-correlations} reports all six
architectures: observed width-256 margin correlations are $0.9746$ for
Fashion-MNIST CNN-LN and $0.9920$ for Covertype ResMLP, compared with
$0.7314$ for ViT and $0.8752$ for FT-Transformer, while disattenuated
values exceed $0.98$ across all six models.

\begin{table}[tbp]
\centering\small
\caption{Pooled pointwise smooth-margin variance shares (\%) over widths
64--1024. Fashion-MNIST uses 2,000 class-balanced probes and Covertype
uses 3,500 probes with natural-prevalence weighting. Shares reflect an
eight-seed average (seed variance divided by eight before normalization).}
\label{tab:pointwise}
\begin{tabular}{llrrrr}
\toprule
Task & Model & Subset & Width & Subset $\times$ width & Seed/8\\
\midrule
Fashion-MNIST & MLP-LN & 95.84 & .44 & .80 & 2.93\\
 & CNN-LN & 94.59 & .73 & 1.09 & 3.59\\
 & ViT & 69.07 & 2.24 & 1.91 & 26.78\\
Covertype & MLP & 98.18 & .35 & .47 & 1.00\\
 & ResMLP & 96.70 & .88 & 1.39 & 1.03\\
 & FT-Transformer & 86.97 & .09 & .62 & 12.31\\
\bottomrule
\end{tabular}
\end{table}

On CIFAR-10 ($K=48$, six seeds, all 10,000 test images), pooled
centered-margin correlations against width 1024 are $0.8391$, $0.8912$,
and $0.8964$ at widths 64, 256, and 512 (disattenuated: $0.9377$,
$0.9936$, and $0.9988$). Pooling single-model (unaveraged) within-input
variance across widths $\{64,256,512,1024\}$ gives 57.0\% subset, 0.5\%
width, 1.6\% subset--width interaction, and 40.9\% seed (comparable to
Table~\ref{tab:pointwise} before dividing seed variance by replicate
count). Shared subset effects thus far outweigh width and interaction
terms even with substantial single-run seed noise.

\section{Sensitivity to the Training Procedure}
\label{sec:procedure-comparison}
We next compare wide-width stability against sensitivity to other
training-procedure changes on the same 100 random candidates.
Fashion-MNIST compares MLP-LN and CNN-LN under AdamW
\citep{loshchilov2019} and Nesterov stochastic gradient descent (SGD) at
widths 256 and 1024 alongside local learning-rate and weight-decay
perturbations. Covertype compares wide widths, local hyperparameter
perturbations, three optimizers (AdamW, momentum SGD, and Lion
\citep{chen2023}), and all three architectures. Because width,
hyperparameter, optimizer, and architecture
changes are qualitatively different interventions, Table~\ref{tab:procedure}
summarizes their average pairwise agreement over each specified grid.

\begin{table}[tbp]
\centering\small
\setlength{\tabcolsep}{4pt}
\caption{Mean Pearson agreement across tested comparison pairs on the
100 random subsets (parentheses: joint candidate-bootstrap SEs).
Comparison sets differ between tasks; Fashion-MNIST averages over MLP-LN
and CNN-LN. Appendix~\ref{app:procedure-configs} specifies the
perturbations and matched pairs for each row.}
\label{tab:procedure}
\begin{tabular}{lcccc}
\toprule
 & \multicolumn{2}{c}{Fashion-MNIST} & \multicolumn{2}{c}{Covertype}\\
Comparison & CE (SE) & Accuracy & CE (SE) & Accuracy\\
\midrule
Seed repeatability & .9710 (.0031) & .9681 & .9599 (.0062) & .9645\\
Wide widths & .9663 (.0043) & .9600 & .9614 (.0056) & .9590\\
Hyperparameter changes & .9098 (.0093) & .9114 & .7987 (.0156) & .8016\\
Optimizers & .9000 (.0131) & .9020 & .6992 (.0303) & .7183\\
Architectures & .4806 (.0732) & .3380 & .6042 (.0422) & .5954\\
\bottomrule
\end{tabular}
\end{table}

On Covertype, agreement is highest across wide widths, followed in order
by the full hyperparameter neighborhood, optimizer changes, and
architecture changes. The wide-width and same-width seed comparisons
give nearly identical raw CE correlations ($0.9614$ and $0.9599$);
they average different pairs with different replicate counts.
Successive CE agreement gaps are $0.163$ (paired
95\% bootstrap CI $[0.138,0.191]$), $0.100$ ($[0.057,0.146]$), and
$0.095$ ($[0.053,0.145]$). Even local learning-rate changes reduce
agreement below wide-width stability by $0.065$ ($[0.046,0.087]$).
Dense models remain tightly aligned under local learning-rate shifts
($0.963$--$0.994$), whereas FT-Transformer drops to $0.728$--$0.748$.
A single aggressive tuning change can disrupt rankings even more than an
average optimizer or architecture switch: doubling ResMLP's weight decay
reduces CE agreement to $0.1947$. The CE reliabilities are approximately
$0.993$ for doubled decay and $0.994$ for the reference. Correcting
for both gives $0.1960$, so training-seed noise accounts for little
of this drop.

Fashion-MNIST exhibits the same endpoints: wide widths are most stable
and architecture switches are most disruptive. Width beats local
learning-rate perturbations by $0.0358$ (95\% bootstrap CI
$[0.0257,0.0481]$) and also yields higher agreement than the average
over all hyperparameter changes. The gap between that average and
agreement across optimizers is only $0.0098$
($[-0.0069,0.0273]$), leaving their middle ordering unresolved, while
architecture changes drop agreement by a further $0.4194$
($[0.2901,0.5570]$). Calibrated CE and accuracy yield the same pattern.
(CIFAR-10 holds architecture and optimizer fixed and is outside this grid.)

Rank metrics mirror these correlations directly. On raw CE, wide-width
comparisons reverse $7.73\%$ of candidate pairs on Fashion-MNIST and
$7.24\%$ on Covertype, versus $33.37\%$ and $29.83\%$ across
architectures. Top-ten selection overlap averages $82.5\%$ and $76.7\%$
across wide widths, compared with $42.5\%$ and $41.1\%$ across
architectures (Spearman and Kendall summaries appear in
Appendix~\ref{app:rank-procedures}, and grid definitions in
Appendix~\ref{app:procedure-configs}).

Preferences depend just as strongly on the evaluation metric. On
Covertype at width 1024, ordinary accuracy and class-balanced accuracy
rankings correlate only $0.241$, $0.214$, and $0.261$ for MLP, ResMLP,
and FT-Transformer, despite high within-metric width stability; ordinary
accuracy and negative CE correlate only $0.611$, $0.435$, and $0.742$.
The two accuracy measures give rare classes very different weights:
each training subset contains just 12 examples of class 4 and 1,219 of
class 2, while balanced accuracy gives both classes equal weight.
Wide models therefore converge to consistent rankings only for a fixed
training procedure and evaluation objective.

\section{Separating Training-data Effects, Seed Noise, and Test-sample Luck}
\label{sec:support}
\label{sec:eval-noise}
Training-seed replication measures repeatability on a fixed test set,
whereas evaluation-block analyses test how much of that signal
generalizes beyond the specific test examples. On Fashion-MNIST's fixed
official test set at width 1024, training-subset effects explain
82.36\%, 73.28\%, and 22.97\% of single-run CE variance for MLP-LN,
CNN-LN, and ViT, with the remainder coming from seed noise. Averaging
over available runs raises candidate-score reliabilities to $0.979$,
$0.965$, and $0.843$. Across widths 64--1024 (after removing mean width
effects and matching run counts), the shared subset component accounts
for 93.33\%, 93.75\%, and 75.94\% of CE variance
(Appendix~\ref{app:fashion}). These components use one full-test score
per trained model. Without scores on disjoint groups of test images,
the subset component includes both population differences and
subset-specific test-sample variation.

To separate those two effects, Covertype evaluates trained networks on
$E=38$ disjoint blocks of 10,000 test examples. After subtracting each
block's mean difficulty, we fit the crossed random-effects model
\begin{equation}
 Z_{k,j,e}=\alpha_k^{\mathrm{pop}}+\beta_{k,j}^{\mathrm{seed}}
 +\gamma_{k,e}^{\mathrm{subset}\times\mathrm{eval}}
 +\varepsilon_{k,j,e},
 \label{eq:eval-anova}
\end{equation}
where $\gamma_{k,e}^{\mathrm{subset}\times\mathrm{eval}}$ captures
which subsets happen to perform better on a particular test block.
Assuming uncorrelated components, independent training replicates, and
exchangeable test blocks with variances $v_{\rm pop}$, $v_{\rm seed}$,
$v_{\rm eval}$, and $v_{\rm res}$, the population reliability of scores
averaged over $J$ runs and $E$ blocks is
\begin{equation}
 R_{\rm pop}^{(J,E)}
 =\frac{v_{\rm pop}}
 {v_{\rm pop}+v_{\rm seed}/J+v_{\rm eval}/E+v_{\rm res}/(JE)}.
 \label{eq:pop-reliability}
\end{equation}
Adding seeds shrinks $v_{\rm seed}/J$ while adding test examples shrinks
$v_{\rm eval}/E$; variance estimators, nonnegative truncation, and
crossed-jackknife standard errors are detailed in
Appendix~\ref{app:uncertainty}.

\begin{table}[tbp]
\centering\small
\caption{Covertype width-1024 population reliability estimates for the
full 380,000-example test set, using each architecture's primary seed
count. Estimates account for both seed and evaluation uncertainty
(parentheses: crossed-jackknife SEs over candidates and test blocks).}
\label{tab:eval-components}
\begin{tabular}{lrrr}
\toprule
Model & CE & Accuracy & Balanced accuracy\\
\midrule
MLP & .9897 (.0015) & .9805 (.0031) & .9911 (.0013)\\
ResMLP & .9885 (.0016) & .9778 (.0030) & .9838 (.0033)\\
FT-Transformer & .8835 (.0174) & .8868 (.0189) & .9116 (.0135)\\
\bottomrule
\end{tabular}
\end{table}

On the full 380,000-example test set, dense models achieve high
population reliability while transformer seed noise remains noticeable
(Table~\ref{tab:eval-components}). With the same seed counts on a single
10,000-example test block, CE population reliability drops to $0.7529$,
$0.8133$, and $0.7602$ for MLP, ResMLP, and FT-Transformer, showing how
strongly test-set size limits ranking precision even after seed
averaging. Which noise source dominates also shifts with width: for
single-run MLP evaluated on one 10,000-example block, training noise
drops from $87.11\%$ of variance at width 8 to $1.67\%$ at width 1024,
where subset--block interaction reaches $24.17\%$
(Figure~\ref{fig:proxy-panels}c). Evaluating the same trained models on
disjoint test halves does not remove seed noise either: FT-Transformer's
width-1024 CE correlation across 190,000-example halves is $0.9901$ when
sharing seeds, dropping to $0.8762$ with independent seed groups.

CIFAR-10 tests shared-image effects using per-image correctness and
complementary 5,000-image test halves. Across its 48 candidates, the
full-test accuracy correlation is $r(64,1024)=0.8913$. Expanding the
covariance into same-image and cross-image terms yields a normalized
same-image contribution of $0.1495$
(Appendix~\ref{app:cifar-shared-images}), while the separately
normalized disjoint-half correlation is $0.6227$ (compared with
within-width half-test correlations of $0.6482$ at width 64 and $0.6811$
at width 1024). Disjoint evaluation thus confirms substantial shared
population signal alongside non-negligible finite-test fluctuations that
seed-only disattenuation cannot remove. The within-width comparisons
score the same six trained models on both halves, so shared training
variation contributes to their agreement. The cross-width comparison
uses independent training seeds at the two widths and disjoint test
images. Its two scores each retain finite-seed noise.

\section{Discussion and Limitations}
\label{sec:discussion}
\paragraph{Why wide preferences stabilize and where open puzzles remain.}
Within a fixed $\mu$P training procedure, stable dataset preferences at
large width align naturally with feature-learning width concentration
\citep{yang2021,yang2022,vyas2023}. If the trained predictions for each
fixed subset concentrate on a width-independent limit, then any pair of
subsets with distinct limiting losses should eventually have a stable
order. Pairs with small loss gaps can still reverse on a finite width
grid. A change of architecture, optimizer, or hyperparameters can change
the limiting losses themselves
\citep{lee2020finite}.

Our finite-width experiments also expose sharp regime-dependent
departures from this asymptotic picture. Across widths 64--1024,
training seeds account for 74.5\% of single-run pointwise margin variance
in ViT and 52.9\% in FT-Transformer, compared with 7.5\% and 7.7\% in
Covertype MLP and ResMLP. After eight-seed averaging, the seed share is
1.0--3.6\% across the four dense and convolutional models
(Table~\ref{tab:pointwise}). Fashion-MNIST ViT also shows a dip in raw
CE agreement at width 512, even as its pooled pointwise margin agreement
with width 1024 rises from $0.7314$ to $0.7520$ between widths 256 and 512
(Table~\ref{tab:pointwise-full-architectures}). Why attention-based models exhibit
much slower seed concentration under $\mu$P at fixed epoch budgets
remains open. Alignment onset also varies sharply across problems:
CIFAR-10 ResNet-18 and Covertype MLP carry strong ranking signal even at
narrow widths, whereas Covertype ResMLP and several pruned coresets
undergo pronounced narrow-to-wide reversals. On constructed coresets,
MLP-probe selections transfer strongly across all three target
architectures while CNN-probe CCS-CNN reverses order against Herding-CNN
across targets, showing that matching probe and target architectures is
neither necessary nor sufficient for optimal transfer.

For practical data curation, these findings suggest drawing proxy models
from an empirically verified aligned width range under the target
training procedure. Given frequent pairwise reversals even among subsets
beating all random draws, narrow proxies are far more reliable for
building a candidate shortlist than for picking a single winner
(Appendix~\ref{app:pruned-transfer}).

\paragraph{Limitations.}
Our experiments test finite width grids up to width 1024 and do not prove
asymptotic convergence or universality across all learning systems. High
correlation across subsets permits pairwise reversals, and high pooled
pointwise agreement permits heterogeneous behavior on individual test
examples. On the procedure-sensitivity grids, Covertype resolves the
ordering between hyperparameter perturbations and optimizer switches,
whereas Fashion-MNIST leaves that middle contrast unresolved.

Design details also bound direct cross-task pooling. The main sweeps use
2,500-example subsets sampled from fixed pools (so candidates overlap),
with $K=100$ and independent width-1024 references on Fashion-MNIST and
Covertype, versus $K=48$ and six sweep seeds without an independent
same-width reference on CIFAR-10; different uncertainty procedures
preclude a single pooled significance test. These class-matched draws
vary individual examples within a source. Selecting among different
pretraining sources or mixtures changes the data distribution, and
single-pass training gives each example a different role from repeated
training on a small subset. In the exploratory
sample-size sweeps (Appendix~\ref{app:sample-size}), learning rate,
weight decay, batch size, and $\mu$P base width change alongside $N$,
leaving the isolated causal effect of training-set size open. Finally,
the pruning comparisons evaluate one fixed subset per construction, and
both the five-subset illustrations and competitive groups were selected
after inspecting benchmark accuracy. Repeating evaluations with fresh
training seeds confirms repeatability on those fixed subsets and test
sets, while variation across repeated subset constructions and new test
samples remains unmeasured. Controlled size sweeps and repeated
constructions across retention rates are natural next steps.

\section{Conclusion}
Within a fixed training procedure, neural-network dataset preferences
become approximately stable across large widths, extending from aggregate
test scores down to individual-example margins and yielding practical
proxy selection gains. Across our tested grids on random subsets,
changing width among wide models disrupts rankings less on average than
changing hyperparameters, optimizer, or architecture. Separating training
randomness from finite test-set effects shows when measured agreement
reflects population signal beyond shared evaluation noise. On
deliberately pruned subsets, broad advantages over random sampling often
survive changes in width, architecture, or optimizer even when individual
pairs exchange places, so small proxies are better suited to screening
shortlists than selecting a single final winner.

\begingroup
\small
\setlength{\bibsep}{3pt plus 1pt minus .5pt}
\bibliographystyle{plainnat}
\bibliography{references}
\endgroup
\clearpage
\appendix
\section{Experimental Protocols}
\label{app:protocol}
\subsection{Covertype}
Train/validation/test counts are 181,012/20,000/380,000. The
class-stratified candidates contain $(911,1219,154,12,41,75,88)$
examples of cover types 1 through 7, respectively.
Only the ten continuous features are standardized using training-pool
statistics; the 44 binary indicators remain binary. MLP has two ReLU
hidden layers of widths $w,w/2$. Each of the two ResMLP blocks first
computes $h=W_1x+b_1$, then outputs
$\operatorname{ReLU}((h+W_2\operatorname{ReLU}(h)+b_2)/\sqrt{2})$.
Both affine maps have $w$ outputs. A $w/2$-unit ReLU layer precedes
the classifier. FT-Transformer uses token dimension $w$ and has
13 tokens (a classification token, ten continuous-feature tokens,
and Wilderness and Soil embeddings), two Pre-LN attention blocks,
two heads, and GELU feedforward layers of inner width $2w$.
Each attention and feedforward branch is scaled by $1/\sqrt{2}$
before addition to its residual stream.

Dense kernels, including the readout, use LeCun-normal initialization
with variance $1/d_{\rm in}$ for input dimension $d_{\rm in}$, and
dense biases start at zero. FT-Transformer
initializes continuous-feature weights, categorical embeddings, and
the classification token independently from $\mathcal N(0,0.5^2)$.
Continuous-feature offsets start at zero and LayerNorm gains at one.
For the main grid, let $\gamma_w=\min(64/w,2)$. The forward pass
multiplies readout logits by $\sqrt{\gamma_w}$ and attention dot products
by $\gamma_w/\sqrt{32}$ before softmax. Under AdamW and Lion the
gradient-update multipliers are $\gamma_w$ for hidden kernels,
$\sqrt{\gamma_w}$ for the readout kernel, and one for all other
parameters. Appendix~\ref{app:procedure-configs} gives the SGD rule.

The primary recipe uses AdamW, 120 epochs, a learning-rate warm-up over
the first 10\% of updates followed by cosine decay,
batch size 50, and $\mu$P base width 64. Validation CE selects
learning rate/weight decay $(.002,.4)$ for MLP, $(.002,1.2)$
for ResMLP, and $(.005,2.0)$ for FT-Transformer. Over the twelve
ordered widths, seed counts are
$(24,24,16,16,16,16,16,12,12,12,10,10)$ for MLP,
$(24,24,20,16,16,16,16,12,12,12,10,10)$ for ResMLP, and
$(20,20,16,16,16,16,16,12,12,10,10,8)$ for FT-Transformer.
The independent width-1024 reference trains 10, 10, and 8 fresh runs
on the same 100 candidate subsets.

For the five illustrated pruning methods, the selection probes train on
the training pool for 80 epochs, with eight independent runs per probe
architecture, width and base width 256, and batch size 250. CCS uses
the mean epoch-10 EL2N score across runs. Herding and Moderate Coreset
use normalized penultimate features from the final epoch, concatenated
across runs. Moderate Coreset uses the ResMLP probe. The adaptations that
combine all three architectures use eight additional width-256 runs per
architecture and measure early and final representations at epochs 15
and 60 (Appendix~\ref{app:pruned-transfer}).

The selected optimizer configurations and all procedure perturbations
are specified below. Narrow standard-parametrization controls use
16 seeds per candidate at each of widths 6, 8, 12, and 16, with
separately validation-selected learning rate and weight decay.

\subsection{Optimizer and hyperparameter configurations}
\label{app:procedure-configs}
Table~\ref{tab:optimizer-configs} gives the selected peak learning rates
and weight decays; Table~\ref{tab:narrow-configs} gives the narrow
standard-parametrization controls. All configurations are held fixed
across candidate subsets.

Both datasets apply decoupled weight decay using the scheduled base
learning rate $\eta_t$. For a parameter $\theta$ subject to decay, the
update is $\theta_{t+1}=(1-\eta_t\lambda)\theta_t-\eta_t a_\theta u_t$,
where $u_t$ is the optimizer update before width scaling and $a_\theta$
is its layer multiplier. Thus the fractional shrinkage is independent
of $a_\theta$ at fixed $\eta_t$ and $\lambda$. Fashion-MNIST decays
only kernels. Covertype decays every MLP and ResMLP parameter.
FT-Transformer exempts biases, LayerNorm parameters, continuous-feature
offsets, and the classification token.

Both SGD implementations use momentum $0.9$. With
$s=w/64$ and $\gamma_w=\min(1/s,2)$, the update multiplier is
$\min(16,\max(1/4,s))$ for input-layer parameters, hidden biases, and LayerNorm
parameters, $1/(\gamma_w s)$ for the readout kernel, and one for
hidden kernels and the readout bias. Covertype Lion uses the AdamW
multipliers with momentum coefficients $(0.9,0.99)$.

\begin{table}[htbp]
\centering\small
\setlength{\tabcolsep}{4pt}
\caption{Validation-selected optimizer configurations at $N=2,500$.
Entries are peak learning rate / weight decay. All use $\mu$P base
width 64 and batch size 50; Fashion-MNIST trains for 80 epochs and
Covertype for 120. Fashion-MNIST uses Nesterov SGD and Covertype
momentum SGD. The ViT SGD entry is the width-256 pruning comparison
in Table~\ref{tab:pruned-pair-transfer}. Dashes indicate untested combinations.}
\label{tab:optimizer-configs}
\begin{tabular}{llccc}
\toprule
Dataset & Model & AdamW & SGD & Lion\\
\midrule
Fashion-MNIST & MLP-LN & .008/.10 & .12/.02 & ---\\
 & CNN-LN & .004/.10 & .08/.01 & ---\\
 & ViT & .004/.10 & .08/.005 & ---\\
\midrule
Covertype & MLP & .002/.4 & .08/.04 & .0002/1.5\\
 & ResMLP & .002/1.2 & .01/.08 & .0001/6\\
 & FT-Transformer & .005/2 & .04/.15 & .0008/12\\
\bottomrule
\end{tabular}
\end{table}

\begin{table}[htbp]
\centering\small
\setlength{\tabcolsep}{4pt}
\caption{Per-width validation-selected standard-parametrization AdamW
controls. Entries are peak learning rate / weight decay. Batch size
and epoch budget match the primary study, with 20 seeds per
Fashion-MNIST candidate and 16 per Covertype candidate.}
\label{tab:narrow-configs}
\begin{tabular}{llcccc}
\toprule
Dataset & Model & $w=6$ & $w=8$ & $w=12$ & $w=16$\\
\midrule
Fashion-MNIST & MLP-LN & .016/.01 & .016/.05 & .016/.05 & .016/.05\\
 & CNN-LN, ViT & .016/.05 & .016/.05 & .016/.05 & .016/.05\\
\midrule
Covertype & MLP & .015/.2 & .015/.2 & .015/.2 & .015/.2\\
 & ResMLP & .008/.1 & .004/.1 & .008/.4 & .004/.4\\
 & FT-Transformer & .010/.4 & .010/.4 & .010/1.5 & .005/1.5\\
\bottomrule
\end{tabular}
\end{table}

\paragraph{Fashion-MNIST grid.}
MLP-LN and CNN-LN are compared under AdamW and Nesterov SGD at widths
256 and 1024. For each optimizer, four one-at-a-time alternatives
multiply learning rate by $0.5$ or $1.5$, or weight decay by $0.25$
or $4$; batch size, base width, and horizon stay fixed. Each alternative
uses eight seeds. The selected SGD configurations and independent
references use ten seeds; primary AdamW uses ten seeds at both widths.
The comparison sets contain eight seed-repeatability pairs, four
wide-width pairs, 32 hyperparameter comparisons (16 learning-rate and 16
weight-decay), four optimizer pairs, and four architecture pairs.
Every perturbation is compared with its matched independent reference.
The pruning study also evaluates ViT at width 256 under Nesterov SGD.
We select the configuration with lowest mean validation-calibrated CE
across eight pilot subsets, searching learning rates
$\{.02,.04,.08,.12\}$ and weight decays $\{.005,.01,.03\}$.
Its pruning comparison pools two independent groups of ten SGD seeds
per candidate.
The separate narrow $\mu$P controls remove the cap on the width-scaling
factor (Appendix~\ref{app:fashion}) and use the primary AdamW learning
rate and weight decay, with 20 seeds at each narrow width.

\paragraph{Covertype grid.}
The six alternatives to each architecture's AdamW recipe
multiply learning rate by $0.5$ or $1.5$, weight decay by $0.5$ or $2$,
or change batch size to 25 or 100 while multiplying learning rate by
$0.7$ or $1.4$, respectively. Each alternative and each SGD/Lion
configuration uses eight seeds per candidate at width 1024. The
independent AdamW reference uses 10, 10, and 8 seeds for MLP, ResMLP,
and FT-Transformer. The comparison sets contain three seed-repeatability
pairs, six wide-width pairs (256 or 512 against independent 1024),
18 tuning pairs, nine optimizer pairs (all three optimizer pairings
per architecture), and nine architecture pairs (all three architecture
pairings per optimizer). Six pairs compare a learning-rate change alone
with its baseline. In Table~\ref{tab:procedure}, optimizer and
architecture comparisons use only the independent width-1024 AdamW
group (10, 10, and 8 runs per candidate) and eight width-1024 runs
per candidate for each of SGD and Lion.

\subsection{CIFAR-10}
\label{app:cifar}
ResNet-18 has a $3\times3$ stem with $k$ channels, four stages with
$k,2k,4k,8k$ channels and two residual blocks each, batch normalization,
and global average pooling \citep{he2016}.
The parameter count is $2724k^2+257k+10$, ranging from 176,402 at
width 8 to 2,856,584,202 at width 1024. The conventional ResNet-18
has $k=64$. We use $k_0=16$ as the reference width for $\mu$P scaling.
With $m=k/16$, convolution kernels use He fan-in initialization and
the readout kernel has initialization standard deviation $1/k$.
SGD learning-rate multipliers are $m$ for the stem and BatchNorm
affine parameters, one for hidden and shortcut convolutions and the
readout bias, and $1/m$ for the readout kernel.
We standardize each color channel using its training-pool mean and
standard deviation. Training uses random $32\times32$ crops after
four-pixel zero padding, random horizontal flips, Nesterov momentum
0.9, and batch size 128. The base learning rate increases linearly
to $0.4$ over the first 5\% of updates, then decays on a cosine schedule.
Activations are
bfloat16 and parameters/statistics float32.
Kernel L2 coefficients are $10^{-3}$ divided by the layer's
learning-rate multiplier, giving a width-independent base shrinkage
coefficient; biases and BatchNorm parameters are not decayed.
Initialization, data order, and augmentation seeds are independent
for each candidate, width, and replicate.

Each candidate contains 2,500 distinct source images (250 per class).
Each model trains from scratch for 7,800 updates (998,400 augmented
presentations, roughly 399.4 passes over its subset). We evaluate the
final model on unaugmented validation and test images.
We checked the shared recipe on four noncandidate subsets using
validation accuracy over the seven-rate grid
$\{0.025,0.05,0.1,0.2,0.4,0.8,1.6\}$. At 7,800 steps and base
decay $10^{-3}$, rate $0.4$ is best on this grid at six widths, while
width 16 favors $0.8$ by 0.245 validation percentage points; the main
experiment uses $0.4$ at every width. Supplementary horizon and decay
checks cover 45 of the 63 combinations of seven widths, three horizons
$(3,900,7,800,15,600)$, and three base decays
$(5\times10^{-4},10^{-3},2\times10^{-3})$; some longer runs improve
validation accuracy, so this recipe is validation-checked without being
globally optimal. Each of the 48 balanced candidates uses six seeds at
all seven widths.

Table~\ref{tab:cifar-extension} reports CIFAR-10 accuracy, seed and
subset variation, six-seed reliability $R$, and width agreement. Subset
SD estimates between-candidate variation after subtracting within-subset
seed noise.

\begin{table}[tbp]
\centering\small
\setlength{\tabcolsep}{3pt}
\caption{CIFAR-10 $\mu$P sweep: 48 shared subsets of 2,500 source images,
six seeds per width. Parameters are in millions; accuracy is in percent
and both SDs are in percentage points. $R$ is six-seed accuracy reliability.
Brackets give 95\% Fisher intervals for raw Pearson agreement with
width 1024. The last column gives the reliability-corrected correlation
$r_{\rm corr}=r/\sqrt{R_w R_{1024}}$, clipped to $[-1,1]$.}
\label{tab:cifar-extension}
\begin{tabular}{rrrrrrcc}
\toprule
Width & Params (M) & Accuracy & Seed SD & Subset SD & $R$
 & $r$ vs.\ 1024 [95\% CI] & $r_{\rm corr}$\\
\midrule
8    & .176     & 72.23 & .556 & .562 & .860 & .6858 [.50,.81] & .7758\\
16   & .701     & 74.74 & .455 & .438 & .848 & .7980 [.66,.88] & .9090\\
32   & 2.798    & 76.32 & .396 & .504 & .907 & .8416 [.73,.91] & .9269\\
64   & 11.174   & 77.32 & .298 & .435 & .927 & .8913 [.81,.94] & .9707\\
256  & 178.586  & 78.29 & .340 & .434 & .907 & .9084 [.84,.95] & 1.0000\\
512  & 714.212  & 78.49 & .305 & .436 & .924 & .9041 [.83,.95] & .9862\\
1024 & 2856.584 & 78.67 & .347 & .448 & .909 & -- & --\\
\bottomrule
\end{tabular}
\end{table}

Ordinary test CE falls from 1.4264 to 0.8945 nats across the grid
(Table~\ref{tab:cifar-ce}). For temperature scaling \citep{guo2017}, we
fit one positive temperature per model by minimizing CE on the 5,000
validation images. We divide the test logits by that temperature before
computing CE. Mean temperatures drop from 2.7218 at width 8 to 1.9484 at
width 1024. Calibration alters CE rankings without changing predicted
labels, and Figure~\ref{fig:width} retains ordinary CE for consistency.

\begin{table}[tbp]
\centering\small
\setlength{\tabcolsep}{5pt}
\caption{CIFAR-10 ordinary and validation-calibrated test CE, in nats,
averaged over the same 48 candidates and six seeds. Correlations compare
seed-averaged candidate scores against width 1024; brackets give raw
Pearson 95\% Fisher intervals.}
\label{tab:cifar-ce}
\begin{tabular}{rrrcc}
\toprule
Width & Ordinary CE & Calibrated CE & Ordinary $r$ [95\% CI] & Calibrated $r$ [95\% CI]\\
\midrule
8    & 1.4264 & .8574 & .5801 [.35,.74] & .6985 [.52,.82]\\
16   & 1.1662 & .7885 & .6313 [.42,.78] & .7637 [.61,.86]\\
32   & 1.0341 & .7415 & .6894 [.50,.81] & .8241 [.71,.90]\\
64   & .9751  & .7120 & .7670 [.62,.86] & .8885 [.81,.94]\\
256  & .9180  & .6830 & .8292 [.71,.90] & .9443 [.90,.97]\\
512  & .9039  & .6774 & .8281 [.71,.90] & .9354 [.89,.96]\\
1024 & .8945  & .6726 & -- & --\\
\bottomrule
\end{tabular}
\end{table}

For the CIFAR-10 pointwise analysis, we evaluate widths
$\{64,256,512,1024\}$ with six independent runs per subset and width.
To correct the pooled centered-margin correlation for seed noise, let
$V_w$ be the mean over test images of the sample variance across subsets
of the six-run mean margin at width $w$. Let $U_w$ be the sample variance
of the margin across runs, averaged over subsets and images. The margin
reliability is $R_w^{m}=\max(10^{-6},1-U_w/(6V_w))$. For widths $w$ and $v$ with
margin reliabilities of at least $0.05$, we divide their observed correlation by
$\sqrt{R_w^{m}R_v^{m}}$ and clip the result to $[-1,1]$.

The pointwise variance shares use the single-run margin estimators in
Appendix~\ref{app:uncertainty}, with equal weight per test image.
The shared-image analysis below uses per-image correctness. We compute
aggregate ordinary and calibrated test CE from uncapped losses. The
50-nat cap applies only to the stored per-image CE arrays.

\paragraph{Shared-image covariance and disjoint evaluation.}
\label{app:cifar-shared-images}
Let $a_{k,w,p}$ be the seed-averaged correctness of candidate $k$ at
width $w$ on test image $p$, and define
\[
 d_{k,w,p}=a_{k,w,p}-\frac{1}{K}\sum_{\ell=1}^K a_{\ell,w,p},
 \qquad \overline a_{k,w}=\frac{1}{P}\sum_{p=1}^P a_{k,w,p}.
\]
Here $K=48$, $P=10,000$, and $s_w$ is the sample standard deviation
of $\overline a_{k,w}$ across candidates. Expanding the covariance
of the full-test scores as a sum over all pairs of test images,
the diagonal (same-image) contribution to Pearson correlation is
\begin{equation}
 r_{\rm same}(w,v)=
 \frac{\displaystyle\sum_{p=1}^{P}\sum_{k=1}^{K}d_{k,w,p}d_{k,v,p}}
 {P^2(K-1)s_ws_v}.
 \label{eq:same-image-correlation}
\end{equation}
It equals $0.1495$ for widths 64 and 1024. Because this diagonal term
combines shared data effects with finite-sample evaluation variance,
it does not isolate test-set inflation on its own. The disjoint-half
check instead correlates scores on complementary 5,000-image halves,
averaging both assignments of widths to halves over 200 random
partitions. Because each half-score correlation uses its own
normalization, $r_{\rm same}$ does not equal the difference between
full-test and disjoint-half correlations. All 200 partitions reuse the
available images and runs. Within a partition, a within-width comparison
shares its six runs across halves, while a cross-width comparison uses
independently trained runs.

\subsection{Uncertainty estimates}
\label{app:uncertainty}
For a fixed configuration, let $q_{k,j}$ be the score of candidate $k$
and run $j$, $\overline q_k$ its mean over $J$ runs, and
$\overline q$ the mean over all $K$ candidates. The between-candidate
and within-candidate seed mean squares are
\[
 \mathrm{MS}_{\rm candidate}=\frac{J}{K-1}
 \sum_k(\overline q_k-\overline q)^2,
 \qquad
 \mathrm{MS}_{\rm seed}=\frac{1}{K(J-1)}
 \sum_{k,j}(q_{k,j}-\overline q_k)^2.
\]
The one-way seed reliability estimator is
\begin{equation}
 R(c)=\max\left(0,
 \frac{\mathrm{MS}_{\rm candidate}-\mathrm{MS}_{\rm seed}}
      {\mathrm{MS}_{\rm candidate}}\right),
\end{equation}
measuring reliability of the $J$-run candidate mean. Spearman
disattenuation \citep{spearman1904} relies on classical measurement-error
assumptions, so clipped or above-one values remain approximate estimates
of latent correlation. On Fashion-MNIST and Covertype, disattenuated
correlations are computed when both reliabilities reach $0.5$ without
clipping. Scalar correlation SEs use 600 candidate bootstrap draws
(with independent bootstrap resamples for summary tables and full
width-sweep tables); procedure-sensitivity contrasts use 2,000 joint
candidate resamples (preserving paired comparisons and recomputing
reliabilities) for 95\% percentile intervals; pointwise SEs use 250
candidate resamples conditional on fixed probes; and sample-size
threshold bounds use 500 resamples retaining unreached thresholds as
right-censored draws to form 68\% (16th--84th percentile) discrete-grid
intervals. On CIFAR-10 (Tables~\ref{tab:cifar-extension} and
\ref{tab:cifar-ce}), the 95\% Fisher interval for a raw Pearson
correlation is $\tanh(\operatorname{arctanh}(r)\pm 1.96/\sqrt{K-3})$,
using the $K=48$ paired candidate means on the fixed test set.
We report disattenuated correlations as point estimates clipped to
$[-1,1]$ because this interval omits uncertainty in the estimated
reliabilities. All scalar-score reliabilities exceed $0.5$.
CIFAR-10 pointwise correlations are reported as point
estimates, disjoint-half statistics average 200 partitions of the same
test images and trained models, and selection regrets condition on the
finite candidate pool and noisy reference scores.

\paragraph{Pointwise variance components.}
For Equation~\ref{eq:pointwise-anova}, each input has a balanced grid
of $K$ subsets, $W$ tested widths, and $J$ runs per cell. Let
$M_S,M_W,M_I,M_E$ be the two-way ANOVA mean squares for subset, width,
interaction, and within-cell seed residual, with respective degrees of
freedom $K-1$, $W-1$, $(K-1)(W-1)$, and $KW(J-1)$. Using the crossed
random-effects moment estimators and $[u]_+=\max(0,u)$, we compute
\[
 \widehat v_S=\left[\frac{M_S-M_I}{WJ}\right]_+,\quad
 \widehat v_W=\left[\frac{M_W-M_I}{KJ}\right]_+,\quad
 \widehat v_I=\left[\frac{M_I-M_E}{J}\right]_+,\quad
 \widehat v_E=M_E .
\]
The width component describes dispersion across the specified width
grid. We average each component over inputs with the probe weights
in Section~\ref{sec:pointwise}, then divide by the sum of the pooled
components. The normalization uses $\widehat v_E/J$ for a $J$-run
mean and $\widehat v_E$ for a single run. Truncating at
each input can raise a small component relative to pooling its signed
estimates first. The resulting percentage also depends on how much
truncation changes the other components.

\paragraph{Crossed test-block estimation.}
For the balanced Covertype design, let $Z_{k,j,e}$ be the score after
subtracting each block's mean across candidates and runs, as in
Equation~\ref{eq:eval-anova}. Write
$z_k=\overline Z_{k,\cdot,\cdot}$,
$z_{k,j}=\overline Z_{k,j,\cdot}$, and
$z_{k,e}=\overline Z_{k,\cdot,e}$.
The candidate ($A$), seed-within-candidate ($S$), candidate--block
interaction ($I$), and residual ($R$) sums of squares are
\begin{align*}
 \mathrm{SS}_A&=JE\sum_k z_k^2,
 &\mathrm{SS}_S&=E\sum_{k,j}(z_{k,j}-z_k)^2,\\
 \mathrm{SS}_I&=J\sum_{k,e}(z_{k,e}-z_k)^2,
 &\mathrm{SS}_R&=\sum_{k,j,e}(Z_{k,j,e}-z_{k,j}-z_{k,e}+z_k)^2.
\end{align*}
Their mean squares divide by $K-1$, $K(J-1)$, $(K-1)(E-1)$,
and $K(J-1)(E-1)$ degrees of freedom, respectively.
With $[a]_+=\max(0,a)$, the component estimates are
\begin{align*}
 \widehat v_{\rm res}&=\mathrm{MS}_R,
 &\widehat v_{\rm seed}&=
 \left[\frac{\mathrm{MS}_S-\mathrm{MS}_R}{E}\right]_+,\\
 \widehat v_{\rm eval}&=
 \left[\frac{\mathrm{MS}_I-\mathrm{MS}_R}{J}\right]_+,
 &\widehat v_{\rm pop}&=
 \left[\frac{\mathrm{MS}_A-\mathrm{MS}_S-\mathrm{MS}_I+\mathrm{MS}_R}{JE}\right]_+.
\end{align*}
Negative component estimates are truncated before computing shares or
reliabilities. For an estimate $\theta$, let $\theta_{-k}$ and
$\theta_{-e}$ denote estimates after deleting one candidate or one
block, and let their respective means be $\overline\theta_{-K}$ and
$\overline\theta_{-E}$. We report
\[
 \widehat{\mathrm{SE}}(\theta)^2=
 \frac{K-1}{K}\sum_k(\theta_{-k}-\overline\theta_{-K})^2
 +\frac{E-1}{E}\sum_e(\theta_{-e}-\overline\theta_{-E})^2.
\]
Each deletion recomputes block centering and the truncated components;
training seeds are not separately deleted. Reliability estimates retain
the specified target numbers of seeds and evaluation blocks during
the jackknife, including when a block is deleted for estimation.

% \subsection{Reproducibility}
%\label{app:reproducibility}
% The Google Colab notebooks, analysis scripts, and seed-averaged result
% tables for Fashion-MNIST, Covertype, and CIFAR-10 will be published at
% \url{https://github.com/saraband2004/archduke}.

\section{Fashion-MNIST Protocol and Additional Results}
\label{app:fashion}

The Fashion-MNIST study draws 100 candidate subsets of 2,500 images
(250 per class) from a fixed, stratified 50,000-image training pool.
The remaining 10,000 official training images form a shared validation
set, and the 10,000 official test images are held out for evaluation.
Standardization uses training-pool statistics. We draw eight additional
subsets from the same pool for pilot tuning. Images can appear in more
than one candidate or pilot subset.
The same candidate subsets are reused across widths, architectures, and
training perturbations.

We evaluate twelve widths \(w=6,8,10,12,16,24,32,64,128,256,512,1024\).
The multilayer perceptron (MLP-LN) has hidden layers of widths \(w\)
and \(w/2\). The convolutional network (CNN-LN) has two \(3\times3\)
convolutions with \(w\) channels, each followed by average pooling,
and a dense layer of width \(w/2\). Both use layer normalization and
GELU activations. The vision transformer (ViT) embeds \(4\times4\)
patches at width \(w\), applies two pre-normalized, two-head attention
blocks, and averages the 49 output tokens before classification.
Its GELU feedforward sublayer expands from $w$ to $2w$ and projects
back to $w$.
Validation selects an 80-epoch horizon from 40, 80, and 120 epochs.
The primary recipe uses batch size 50, base width 64, and
\(\mu\)P AdamW with learning rates .008 for MLP-LN and .004
for CNN-LN/ViT, with kernel weight decay .10.
For MLP-LN and CNN-LN, replicate counts across the twelve widths are
\(24,24,24,20,20,14,14,12,12,10,10,10\); for ViT they are
\(28,28,28,24,24,20,20,20,20,18,18,18\).
The width-1024 reference uses an independent seed group with
10, 10, and 18 replicates, respectively. The pointwise analysis
uses the first eight primary replicates at each of five wide widths.

For the primary AdamW runs, the hidden-kernel learning-rate multiplier
is \(\gamma_w=\min(64/w,2)\). We scale the learning rate for the readout
kernel and the output logits by \(\sqrt{\gamma_w}\), and the ViT attention
dot products by \(\gamma_w/\sqrt{32}\). All remaining parameters use
the base learning rate, which also sets the per-step kernel shrinkage
(Appendix~\ref{app:procedure-configs}). The uncapped control uses
\(\gamma_w=64/w\). Both it and the separately validation-tuned standard
parametrization use 20 replicates at widths 6, 8, 12, and 16.
With uncapped scaling, raw-CE correlations against the independent
width-1024 reference rise from $.238,.023,.252$ at width 6 to
$.572,.626,.506$ at width 16 for MLP-LN, CNN-LN, and ViT, respectively.
Appendix~\ref{app:procedure-configs} specifies all
selected control configurations and the optimizer/hyperparameter grid.

\begin{table}[t]
\centering
\small
\caption{Fashion-MNIST raw-CE variance decomposition conditional on
the fixed official test set. Single-run subset and seed shares refer
to width 1024. \(R_J\) is reliability of the corresponding
\(J\)-replicate mean. The last column is the shared-subset share
of variance across seed-averaged wide scores after removing width
means, using widths 64--1024 and balanced replicate counts
\(J=10,10,18\). Parentheses give delete-one-subset jackknife SEs;
variance shares are percentages and their SEs are percentage points.}
\label{tab:fashion-ce-variance}
\begin{tabular}{lrrrrr}
\toprule
Family & \(J\) & Subset (\%) & Seed (\%) & \(R_J\) & Wide subset (\%)\\
\midrule
MLP-LN & 10 & 82.36 & 17.64 & .979 (.003) & 93.33 (.89)\\
CNN-LN & 10 & 73.28 & 26.72 & .965 (.005) & 93.75 (.81)\\
ViT & 18 & 22.97 & 77.03 & .843 (.024) & 75.94 (2.89)\\
\bottomrule
\end{tabular}
\end{table}

Table~\ref{tab:fashion-ce-variance} separates training-subset effects
from training-seed variation conditional on the fixed official test set.
ViT's single-run CE remains dominated by seed noise even at width 1024.
Independent seed-group agreement supports the estimated repeatability
while remaining conditional on the fixed test set.

For each trained model, we multiply the logits by the inverse temperature
that minimizes validation CE over 29 logarithmically spaced values
from 0.12 to 2.50, then apply that value to its test logits.
At width 1024, raw and calibrated CE rankings correlate at .960, .976,
and .953 for MLP-LN, CNN-LN, and ViT, whereas negative raw CE and
accuracy correlate at only .708, .773, and .641, showing clear metric
dependence. For ViT, calibrated-CE agreement with the independent
width-1024 reference falls from $.8078$ at width 256 to $.7416$ at
width 512. Accuracy agreement falls from $.8637$ to $.8240$.

The selection-utility results in Section~\ref{sec:selection-utility}
use the same primary and independent-reference seed groups;
Appendix~\ref{app:selection} gives definitions and fuller width grids.

\subsection{Five constructed coresets}
\label{app:fashion-pruning}
The five-subset illustration uses the same 50,000-image pool and one
fixed subset of 2,500 images per method--probe pair (250 examples per
class). Separate ensembles of eight width-256 MLP-LN or CNN-LN probes
train for 80 epochs on the training pool alone (base width 64, batch
size 100), excluding validation and test images. For coverage-centric
coreset selection (CCS) \citep{zheng2023ccs}, each image's EL2N
difficulty score \citep{paul2021} is the Euclidean distance between
its predicted class probabilities and one-hot label after epoch 10,
averaged over the eight probes. Within each class we discard the hardest 10\%,
divide the remaining score range into 25 equal-width bins, and sample
without replacement, splitting the budget evenly among nonempty bins
and redistributing unused places from sparse bins.
Kernel Herding \citep{chen2010herding} greedily matches class feature
means using the concatenated, unit-normalized penultimate
representations from the eight probes after epoch 80.
Each is applied with both probe architectures. Moderate Coreset
\citep{xia2023moderate} uses the CNN-probe representations, selecting
the 250 examples per class whose Euclidean distances to the class
centroid lie closest to the median distance. All five subsets remain
fixed across target architectures, widths, and training replicates and
are evaluated under the primary 80-epoch recipe above.

The adapted constructions in Appendix~\ref{app:pruned-transfer} that
combine probe architectures use separate width-256 MLP-LN, CNN-LN, and
ViT ensembles (eight seeds each) trained on the full training pool for
60 epochs. They record class probabilities and projected penultimate
features at epochs 8 and 60, and track margins and forgetting events
across epochs.

For the primary width curves, the random baseline is the maximum
seed-averaged test accuracy among the 100 random candidates at each
width and target architecture. At width 1024, we select that random
winner with the primary seed group and evaluate both it and all five
coresets with the independent reference group ($J=10,10,18$ for MLP-LN,
CNN-LN, and ViT), yielding reference accuracies of 84.032\%, 87.874\%,
and 81.6267\% for the random winners. This separates selection from
evaluation with respect to training seeds on the shared official test
set; standard errors in Figure~\ref{fig:fashion-pruning} and
Table~\ref{tab:fashion-pruning-metrics} condition on these test images
and fixed subsets.

\begin{table}[tbp]
\centering\small
\caption{Width-1024 accuracy gains in percentage points over the
architecture-specific selected best-of-100 random baseline. The random
winner is selected using primary seed means; all reported contrasts
use independent reference training seeds on the same official test set.}
\label{tab:fashion-pruning-transfer}
\begin{tabular}{lrrr}
\toprule
Selected subset & MLP-LN & CNN-LN & ViT\\
\midrule
CCS-MLP & $+1.47$ & $+0.79$ & $+1.39$\\
Herding-MLP & $+0.44$ & $+0.49$ & $+0.47$\\
Herding-CNN & $+0.24$ & $+0.15$ & $+0.23$\\
CCS-CNN & $+0.45$ & $-0.14$ & $-0.25$\\
Moderate Coreset & $-3.37$ & $-2.88$ & $-2.48$\\
\bottomrule
\end{tabular}
\end{table}

Table~\ref{tab:fashion-pruning-percentiles} lists the tested widths at
which each constructed subset outperforms at least 90 of the 100 random
candidate means on accuracy within the same architecture. Moderate
Coreset never meets this threshold (peaking at 89/100 on CNN-LN at
width 6), and from width 64 onward it trails all 100 random candidates
on all three architectures.

\begin{table}[tbp]
\centering\small
\caption{Tested widths at which each fixed constructed subset beats
at least 90/100 random candidate mean accuracies under the primary
recipe. Ranges include only the tested grid
$\{6,8,10,12,16,24,32,64,128,256,512,1024\}$.
The final column counts qualifying target--width combinations out of 36.}
\label{tab:fashion-pruning-percentiles}
\begin{tabular}{lcccc}
\toprule
Subset & MLP-LN & CNN-LN & ViT & Count\\
\midrule
CCS-MLP & 8--1024 & 8--1024 & 8--1024 & 33\\
Herding-MLP & 6--1024 & 6--1024 & 6--1024 & 36\\
Herding-CNN & 8--1024 & 6--1024 & 6--1024 & 35\\
CCS-CNN & 24--1024 & 10--1024 & None & 17\\
Moderate Coreset & None & None & None & 0\\
\bottomrule
\end{tabular}
\end{table}

\begin{table}[tbp]
\centering\small
\setlength{\tabcolsep}{4pt}
\caption{The five constructed Fashion-MNIST subsets at width 1024,
evaluated with independent reference training seeds. Parentheses give
training-seed SEs; accuracy is in percent and its SE is in percentage
points. Losses are in nats. These means also supply the gains in
Table~\ref{tab:fashion-pruning-transfer}.}
\label{tab:fashion-pruning-metrics}
\begin{tabular}{llrrr}
\toprule
Target & Subset & Accuracy (\%) & Raw CE & Calibrated CE\\
\midrule
MLP-LN & CCS-MLP & 85.504 (.024) & .8168 (.0026) & .5212 (.0010)\\
 & Herding-MLP & 84.474 (.047) & .8003 (.0028) & .5303 (.0014)\\
 & Herding-CNN & 84.269 (.059) & .8163 (.0048) & .5414 (.0021)\\
 & CCS-CNN & 84.486 (.033) & .8082 (.0023) & .5331 (.0010)\\
 & Moderate Coreset & 80.658 (.045) & 1.1441 (.0040) & .6798 (.0021)\\
\midrule
CNN-LN & CCS-MLP & 88.662 (.032) & .5567 (.0018) & .4007 (.0012)\\
 & Herding-MLP & 88.362 (.041) & .5167 (.0035) & .3906 (.0020)\\
 & Herding-CNN & 88.024 (.051) & .5324 (.0026) & .4021 (.0013)\\
 & CCS-CNN & 87.732 (.057) & .5761 (.0037) & .4200 (.0024)\\
 & Moderate Coreset & 84.993 (.065) & .7834 (.0028) & .5197 (.0012)\\
\midrule
ViT & CCS-MLP & 83.018 (.093) & .9980 (.0055) & .5866 (.0024)\\
 & Herding-MLP & 82.099 (.080) & .9919 (.0069) & .6001 (.0034)\\
 & Herding-CNN & 81.855 (.096) & 1.0146 (.0062) & .6115 (.0028)\\
 & CCS-CNN & 81.378 (.106) & 1.0548 (.0085) & .6231 (.0035)\\
 & Moderate Coreset & 79.151 (.110) & 1.3021 (.0116) & .7272 (.0042)\\
\bottomrule
\end{tabular}
\end{table}

On independent wide seeds, CCS-MLP achieves the highest accuracy and
Moderate Coreset the lowest across all three targets, while intermediate
gaps can be tight (CCS-CNN and Herding-MLP differ by only 0.012
percentage points on MLP-LN). Loss rankings diverge from accuracy
(Table~\ref{tab:fashion-pruning-metrics}): Herding-MLP attains the
lowest raw CE on all three targets, whereas calibrated CE favors CCS-MLP
on MLP-LN and ViT and Herding-MLP on CNN-LN, with middle-rank swaps on
both raw and calibrated CE across widths. Narrow controls remain
sensitive to parametrization as well: under validation-tuned standard
parametrization, CCS-MLP minus Herding-MLP shifts from $-1.41$, $+0.07$,
and $-1.16$ percentage points at width 6 (leaving CNN-LN essentially
tied) to $+1.30$, $+1.20$, and $+0.75$ at width 16, and Herding-CNN
beats 85/100 random candidates on CNN-LN at width 12 versus 94/100 under
the primary $\mu$P recipe.

\section{Additional Agreement and Selection Results}
\label{app:additional-agreement}
\subsection{Transfer across fixed pruned subsets}
\label{app:pruned-transfer}
Table~\ref{tab:coreset-map} identifies the 20 fixed constructions per task.
EL2N is the Euclidean distance between predicted probabilities and the
one-hot label, and GraNd is the loss-gradient norm \citep{paul2021}.
Both baseline scores use epoch 10. AUM is the true-class logit minus
the largest competing logit, averaged over probe evaluations. The
forgetting score counts correct-to-incorrect transitions
\citep{toneva2019}, assigning the number of evaluations to examples
never classified correctly. Adapted kernel matching uses Gaussian and
linear kernels on image, patch, and edge features for Fashion-MNIST or
continuous and categorical features for Covertype. The three-probe
variants also use learned representations and trim low-margin examples.

\begin{table}[tbp]
\centering\footnotesize
\caption{Fixed training-subset constructions. The default probe is CNN-LN
on Fashion-MNIST (F) and ResMLP on Covertype (C). All denotes the
three probe families for that task. The final column identifies the
tasks on which a construction meets the competitive-group criterion.
All selections except global EL2N-Hard preserve class counts.}
\label{tab:coreset-map}
\begin{tabular}{@{}>{\raggedright\arraybackslash}p{.255\linewidth}@{\hspace{.015\linewidth}}l@{\hspace{.018\linewidth}}>{\raggedright\arraybackslash}p{.485\linewidth}@{\hspace{.015\linewidth}}c@{}}
\toprule
Construction & Probe & Selection rule & Group\\
\midrule
\multicolumn{4}{@{}l}{\emph{Baselines}}\\
EL2N-Hard (global) & Default & Largest EL2N scores across classes & ---\\
EL2N-Hard & Default & Largest EL2N scores within class & ---\\
EL2N-Easy & Default & Smallest EL2N scores & ---\\
GraNd-Hard & Default & Largest gradient norms & ---\\
Forgetting & Default & Highest forgetting scores & ---\\
AUM Clean-Boundary & Default & Lowest margins above the bottom decile & ---\\
CCS-CNN / CCS-ResMLP & Default & Sample across trimmed EL2N bins & ---\\
Moderate Coreset & Default & Feature distance nearest the median distance to the class centroid & ---\\
$k$-Center Greedy & Default & Start near the centroid, then pick the point farthest from the selected set & ---\\
Herding-CNN / Herding-ResMLP & Default & Greedily match the class feature mean & F\\
CCS-MLP & MLP & Sample across trimmed EL2N bins & F\\
Herding-MLP & MLP & Greedily match the class feature mean & F, C\\
\midrule
\multicolumn{4}{@{}l}{\emph{Adapted constructions}}\\
Input-space RBF-MMD & None & Match kernel means of input features & F, C\\
Tri-Arch RKHS (Clean) & All & Match the trimmed class kernel mean & F, C\\
Clean-CCS & All & Match features across early EL2N bins & F, C\\
AUM Spectrum & All & Match features across mean-margin bins & F, C\\
Clean-Forgetting & All & Match features across forgetting-score bins & F, C\\
Adapted GradMatch & All & Trim large gradient norms and match early error--feature products \citep{killamsetty2021} & F, C\\
Sub-Mode Moderate / Habitat-Moderate & All & Match features within distance bands in six visual clusters (F) or wilderness areas (C) & F, C\\
Tempered RKHS / CRAIG $k$-Medoids & All & Weight harder examples more (F) or select representatives of density-weighted clusters (C) & F, C\\
\bottomrule
\end{tabular}
\end{table}

We retain all 20 in the width and architecture summaries. To focus on
closer competitors,
Table~\ref{tab:pruned-pair-transfer} also tracks a fixed competitive
group on each task (11 constructions on Fashion-MNIST and nine on
Covertype, yielding 55 and 36 pairs versus 190 across all 20
constructions and 4,950 across 100 random draws). Each competitive group
comprises the constructions reaching the random 90th percentile in at
least three quarters of the tested settings (89 on Fashion-MNIST, 72 on
Covertype).

A pair reverses when its seed-averaged ordinary test accuracy difference
changes sign across two settings (ties remain in the denominator); we
compute reversal fractions within each comparison and average across
comparisons. Across all 20 constructions, reversal rates for widths 6,
64, and 256 against the independent width-1024 reference are 17.6\%,
5.3\%, and 1.3\% on Fashion-MNIST and 10.4\%, 1.4\%, and 1.4\% on
Covertype; changing architecture at width 1024 reverses 11.8\% and
4.4\%. Including weak constructions that sit far apart in accuracy makes
overall orderings appear more stable. All-construction rates and the
width-64 row in Table~\ref{tab:pruned-pair-transfer} are computed from
seed-averaged accuracies rounded to six decimals, while remaining rows
use full floating-point precision.

Fashion-MNIST width, seed, and hyperparameter comparisons average
MLP-LN and CNN-LN, while its optimizer comparison includes both at
width 1024 and ViT at width 256; Covertype averages all three
architectures throughout. On both tasks, the architecture row averages
all three pairs at width 1024 under AdamW. Learning-rate perturbations
multiply the baseline rate by 0.5 or 1.5; Covertype additionally varies
batch size from 50 to 25 or 100 with matching learning-rate scaling.
Weight decay is multiplied by 0.25 or 4 on Fashion-MNIST and by 0.5 or 2
on Covertype, comparing each perturbation against the baseline. SGD uses
Nesterov momentum on Fashion-MNIST and standard momentum on Covertype.
Because some optimizer comparisons pool groups with different replicate
counts, their reversal rates also reflect differences in seed precision.

\paragraph{Choosing a shortlist at small width.}
For each of the six dataset--architecture targets, we ranked all 20
fixed constructions by mean validation accuracy at a proxy width and
evaluated the proxy choice against the highest observed test accuracy
among the 20 at width 1024 using independent training seeds.
Table~\ref{tab:pruned-shortlist} reports both the test accuracy loss of
committing to the top-ranked subset and how often a five-subset
shortlist contains the width-1024 winner. At width 6, the top choice
already beats the best of 100 random means in all six targets by
0.68--1.71 percentage points, yet recovers the best constructed subset
only once; by width 32, a five-subset shortlist retains the observed
best in all six cases. These results evaluate small models trained on
already-constructed subsets (using small probes to build the subsets
themselves would require a separate experiment).

\begin{table}[tbp]
\centering\small
\caption{Validation screening of 20 fixed pruned subsets within each
target architecture (counts out of six targets). The final column gives
the largest width-1024 test accuracy gap, in percentage points, between
the proxy's top choice and the observed best of the 20.}
\label{tab:pruned-shortlist}
\begin{tabular}{crrc}
\toprule
Proxy width & First choice is best & Top five include best & Largest gap (pp)\\
\midrule
6  & 1/6 & 4/6 & 0.876\\
16 & 0/6 & 5/6 & 0.866\\
32 & 3/6 & 6/6 & 0.435\\
64 & 5/6 & 6/6 & 0.013\\
\bottomrule
\end{tabular}
\end{table}

\subsection{Selection utility across widths}
\label{app:selection}
For each architecture and width $w$, let $A_w$ contain the ten candidates
with lowest mean validation CE across the primary training runs. Let
$L_w$ denote their mean \emph{test} CE under independent width-1024
training seeds, and let $\overline L$ be the same group's mean test CE
over all 100 candidates. Retained gain and excess loss relative to the
primary width-1024 selector are
\begin{equation}
 G_w=\frac{\overline L-L_w}{\overline L-L_{1024}},
 \qquad D_w=L_w-L_{1024}.
\end{equation}
Values above $100\%$ indicate that the proxy selection had lower observed
test CE than the selection made by the finite width-1024 reference. At
width 1024, $G_{1024}=1$ and $D_{1024}=0$ by construction. We use all
available training replicates, including 10/10/18 independent evaluation
replicates for the three Fashion-MNIST architectures and 10/10/8 for
Covertype (Appendices~\ref{app:protocol} and \ref{app:fashion}). For
each of 600 bootstrap draws, we sample 100 candidate indices with
replacement, use the same indices at every width and in both seed groups,
and repeat both top-ten selections. The resulting SEs in
Table~\ref{tab:selection-utility} condition on the observed training-seed
means and the validation and test examples.

To isolate transfer across training seeds on a fixed test set,
Table~\ref{tab:selection-width-grid} also reports the result of ranking
the primary runs by \emph{test} CE and evaluating the selected candidates
on those same test examples with independent seeds. Under this rule the
width-1024 gains are $0.0321$, $0.0289$, and $0.0236$ nats on Fashion-MNIST
and $0.0110$, $0.0159$, and $0.0117$ on Covertype (table column order).
The width-256 selectors recover $98.8$--$101.5\%$ of those gains while
sharing five to nine of their top ten with the independent evaluation
group's top ten. Section~\ref{sec:selection-utility} compares selection
and evaluation on disjoint CIFAR-10 test halves, and
Section~\ref{sec:eval-noise} quantifies test-sample variation on Covertype.

\begin{table}[tbp]
\centering\small
\setlength{\tabcolsep}{5pt}
\caption{Test CE gain retained by top-ten selection at width $w$
($100G_w$). Both selectors in each comparison use the indicated split.
All selections are evaluated by independent width-1024 seeds on the
test set. Values are point estimates computed from the exported
candidate means.}
\label{tab:selection-width-grid}
\begin{tabular}{r rrr rrr}
\toprule
 & \multicolumn{3}{c}{Fashion-MNIST} & \multicolumn{3}{c}{Covertype}\\
\cmidrule(lr){2-4}\cmidrule(lr){5-7}
Width & MLP-LN & CNN-LN & ViT & MLP & ResMLP & FT-Transformer\\
\midrule
\multicolumn{7}{l}{\emph{Selected on validation CE}}\\
6 & 19.4 & 13.4 & 94.4 & 31.2 & 6.2 & 62.6\\
8 & 54.7 & 34.4 & 120.3 & 39.8 & 31.1 & 52.1\\
10 & 62.6 & 56.5 & 61.5 & 64.7 & 48.2 & 79.5\\
12 & 74.9 & 15.7 & 96.5 & 65.9 & 22.1 & 74.1\\
16 & 70.8 & 41.2 & 15.4 & 89.5 & 52.1 & 85.6\\
24 & 73.9 & 91.3 & 58.6 & 93.7 & 69.8 & 79.9\\
32 & 91.1 & 92.8 & 36.6 & 98.7 & 88.3 & 97.0\\
64 & 71.4 & 83.4 & 75.8 & 98.7 & 100.6 & 94.5\\
128 & 66.0 & 99.3 & 130.9 & 107.1 & 107.0 & 100.3\\
256 & 94.4 & 98.7 & 112.8 & 97.0 & 105.5 & 103.8\\
512 & 105.8 & 95.2 & 105.4 & 99.3 & 101.3 & 98.3\\
1024 & 100.0 & 100.0 & 100.0 & 100.0 & 100.0 & 100.0\\
\midrule
\multicolumn{7}{l}{\emph{Selected on the same test examples}}\\
8 & 37.1 & 24.7 & 59.0 & 25.2 & $-6.8$ & 27.0\\
16 & 54.0 & 53.2 & 46.7 & 85.0 & 36.9 & 75.7\\
64 & 84.6 & 96.2 & 91.5 & 100.0 & 97.2 & 92.3\\
256 & 99.8 & 100.1 & 101.5 & 100.0 & 98.8 & 99.2\\
512 & 102.1 & 93.8 & 89.8 & 100.0 & 99.2 & 90.6\\
\bottomrule
\end{tabular}
\end{table}

\subsection{Rank-based procedure comparisons}
\label{app:rank-procedures}
Table~\ref{tab:procedure-ranks} reports raw-CE Spearman and Kendall
correlations over the same comparison pairs as Table~\ref{tab:procedure}.
The reversal fraction counts unordered candidate pairs whose score
differences have opposite signs under the two configurations; top-ten
overlap is their common selected fraction. Each entry averages over
the configuration pairs in its comparison set. Fashion-MNIST includes
MLP-LN and CNN-LN under AdamW/SGD, while Covertype includes all three
families under AdamW/SGD/Lion (exact grids in
Appendix~\ref{app:procedure-configs}).

Rank-correlation SEs use 2,000 joint candidate bootstrap draws on fixed
seed-averaged score vectors; reversal and overlap columns are descriptive
means, and paired bootstrap CIs in Section~\ref{sec:procedure-comparison}
apply to Pearson contrasts only.

Correcting each ordinary-CE Pearson correlation for both configurations'
seed reliabilities before averaging gives, in table row order,
$1.002$, $0.999$, $0.957$, $0.928$, and $0.497$ on Fashion-MNIST and
$1.003$, $1.003$, $0.841$, $0.735$, and $0.635$ on Covertype. These
estimates condition on the fixed test set. Values slightly above one
reflect uncertainty in the estimated reliabilities.

\begin{table}[tbp]
\centering\small
\setlength{\tabcolsep}{3pt}
\caption{Procedure sensitivity measured by ranks. Correlations are
means (joint candidate-bootstrap SEs); reversal and overlap columns
are percentages without SEs. Original CE scores have no ties.}
\label{tab:procedure-ranks}
\begin{tabular}{lrrrrr}
\toprule
Comparison & Pairs & Spearman $\rho$ & Kendall $\tau_b$ & Reversal & Overlap\\
\midrule
\multicolumn{6}{c}{Fashion-MNIST}\\
Seed repeatability & 8 & .970 (.004) & .860 (.009) & 7.02 & 82.5\\
Wide widths & 4 & .963 (.006) & .845 (.013) & 7.73 & 82.5\\
Hyperparameter changes & 32 & .907 (.011) & .751 (.014) & 12.46 & 71.9\\
Optimizers & 4 & .894 (.018) & .723 (.022) & 13.83 & 72.5\\
Architectures & 4 & .468 (.077) & .333 (.058) & 33.37 & 42.5\\
\midrule
\multicolumn{6}{c}{Covertype}\\
Seed repeatability & 3 & .957 (.009) & .865 (.013) & 6.77 & 83.3\\
Wide widths & 6 & .957 (.008) & .855 (.012) & 7.24 & 76.7\\
Hyperparameter changes & 18 & .796 (.018) & .643 (.018) & 17.86 & 56.7\\
Optimizers & 9 & .668 (.038) & .496 (.031) & 25.18 & 45.6\\
Architectures & 9 & .559 (.051) & .403 (.040) & 29.83 & 41.1\\
\bottomrule
\end{tabular}
\end{table}

\subsection{Pointwise agreement across all model families}
\label{app:pointwise-correlations}
Table~\ref{tab:pointwise-full-architectures} reports pooled centered
smooth-margin correlations against width 1024 for all six
dataset--architecture combinations, using eight training seeds at each
width. We give equal weight to the 2,000 class-balanced Fashion-MNIST
test inputs and weight the 3,500 stratified Covertype inputs by natural
class prevalence. To correct for training-seed noise, let $B_x$ and $W_x$
be the between-candidate and within-candidate seed mean squares of the
margin at input $x$ for a given width
(Appendix~\ref{app:uncertainty}). With input weights $a_x$, the pooled
reliability is $R_w=\sum_x a_x\max(0,B_x-W_x)/\sum_x a_x B_x$.
Here the signal mean-square difference is truncated at each input
before pooling. The CIFAR-10 margin reliability in
Appendix~\ref{app:cifar} pools the signed differences first.
The corrected width-256 correlation divides the observed correlation by
$\sqrt{R_{256}R_{1024}}$.
Candidate-bootstrap SEs use 250 resamples conditional on the fixed inputs.
For single-run repeatability at width 1024, we center each input's margin
by its mean across candidates and runs. For each candidate and each of
four disjoint seed pairs, we take the cosine similarity between the two
centered margin vectors over inputs, using the same input weights. We
average these similarities over pairs and candidates.

\begin{table}[tbp]
\centering\small
\setlength{\tabcolsep}{3pt}
\caption{Pointwise smooth-margin agreement with width 1024 (parentheses:
candidate-bootstrap SEs; values below $0.00005$ are written as $<.0001$).
The final column gives the reliability-corrected width-256 correlation.
Correlations measure shared subset-induced margin shifts across inputs.}
\label{tab:pointwise-full-architectures}
\begin{tabular}{llrrr}
\toprule
Dataset & Model & $r_{256,1024}$ & $r_{512,1024}$ & $r^{\rm corr}_{256,1024}$\\
\midrule
Fashion-MNIST & MLP-LN & .9766 (.0002) & .9818 (.0002) & .9976 (.0002)\\
 & CNN-LN & .9746 (.0004) & .9825 (.0002) & .9966 (.0003)\\
 & ViT & .7314 (.0024) & .7520 (.0023) & .9861 (.0024)\\
\midrule
Covertype & MLP & .9947 (.0001) & .9970 ($<.0001$) & .9995 (.0001)\\
 & ResMLP & .9920 (.0003) & .9954 (.0002) & .9979 (.0003)\\
 & FT-Transformer & .8752 (.0026) & .8770 (.0024) & .9975 (.0017)\\
\bottomrule
\end{tabular}
\end{table}

\section{Exploratory Sample-size Dependence}
\label{app:sample-size}
\label{sec:sample-size}
Define $w_{\rm align}^{\tau}(N)$ as the smallest tested width whose
agreement reaches $\tau$ and stays at least $\tau$ at every larger
tested width, including 1024. At each training size, we correlate
candidate means at each smaller width with the width-1024 means from
the same sweep. At width 1024 itself, $r_{\rm half}$ is the Pearson
correlation across candidates between scores averaged separately over
two disjoint halves of the training seeds. Raw agreement at that width
is the Spearman--Brown estimate $r_{\rm SB}=2r_{\rm half}/(1+r_{\rm half})$.
Seed-corrected agreement there is $r_{\rm SB}/R_{1024}$ when the
reliability of the full seed mean $R_{1024}$ reaches $0.5$.

\begin{figure}[htbp]
\centering
\includegraphics[width=\linewidth]{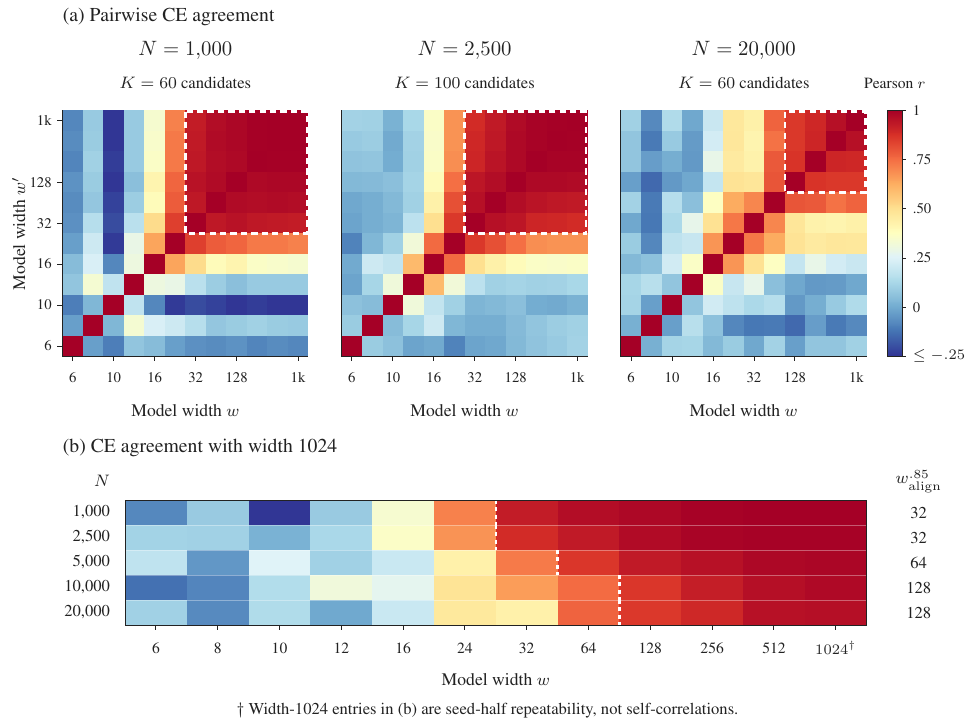}
\caption{Covertype ResMLP agreement of seed-averaged ordinary test CE
on the 380,000-example test set.
(a) Raw Pearson width correlations at $N=1,000,2,500,20,000$, with unit
self-correlations on the diagonal.
(b) Agreement with width 1024 across all five training-set sizes
($K=100$ at $N=2,500$; $K=60$ elsewhere), using Spearman--Brown
seed-repeatability estimates in the final column.
Dashed lines mark persistent alignment widths $w_{\rm align}^{.85}$
($32,32,64,128,128$; dashed boxes in (a) mark the alignment-width cutoff
and may include interior pairs below $.85$). Both panels share one color
scale saturating below $-.25$; training recipes vary with $N$.}
\label{fig:covertype-size-heatmaps}
\end{figure}

For Covertype ResMLP at $N=(1,000,2,500,5,000,10,000,20,000)$, raw CE
thresholds at $\tau=0.85$ shift upward as $(32,32,64,128,128)$ and
ordinary-accuracy thresholds as $(32,32,128,128,128)$.
Figure~\ref{fig:covertype-size-heatmaps}(a) illustrates this shift:
agreement between widths 32 and 1024 drops from $0.9251$ at $N=1,000$
and $0.8837$ at $N=2,500$ to $0.4288$ at $N=20,000$, while panel (b)
shows the intermediate transition at $N=5,000$ ($w_{\rm align}^{.85}=64$).
Seed-corrected CE thresholds $(32,32,64,128,64)$ are nonmonotone,
however, and the sweep varies $\mu$P base width (64 to 128 to 256),
learning rate, weight decay, batch size, and seed counts alongside $N$
at a fixed 120-epoch budget, so it captures an $N$-dependent tuned
recipe without isolating training-set size at fixed updates.

Fashion-MNIST's CNN-LN sweep uses 100 candidates at
$N=1,000,2,500,10,000$ (Table~\ref{tab:fashion-size}). Accuracy and
seed-corrected CE thresholds rise with $N$, whereas at $N=10,000$
observed raw CE never clears a persistent $0.80$ or $0.85$ plateau:
width-1024 CE reliability ($0.7375$) and seed-half repeatability
($0.7393$) both fall below the threshold, and only 17.2\% and 1.0\% of
bootstrap draws reach $0.80$ and $0.85$. The underlying alignment width
therefore remains unresolved even after temperature calibration. At
$N=10,000$ each subset uses one fifth of the Fashion-MNIST pool, while
the base width, batch size, and replicate counts also change. This sweep
does not identify which change reduced the reliability of raw CE.

\begin{table}[htbp]
\centering\small
\caption{Fashion-MNIST CNN-LN persistent alignment widths at
$\tau=0.85$ under size-specific recipes. NR indicates the threshold is
not reached on the tested grid due to seed-repeatability limits.}
\label{tab:fashion-size}
\begin{tabular}{rrrrr}
\toprule
$N$ & Raw CE & Calibrated CE & Accuracy & Seed-corrected CE\\
\midrule
1,000 & 24 & 24 & 24 & 24\\
2,500 & 64 & 64 & 64 & 32\\
10,000 & NR & NR & 256 & 128\\
\bottomrule
\end{tabular}
\end{table}

\begin{table}[tbp]
\centering\small
\setlength{\tabcolsep}{5pt}
\caption{Finite-grid uncertainty for exploratory raw-CE alignment
thresholds at $\tau=.85$: central 68\% candidate-bootstrap percentile
intervals over discrete tested widths (retaining NR in quantiles) and
percentage of draws attaining a persistent threshold. Recipes vary with $N$.}
\label{tab:size-threshold-uncertainty}
\begin{tabular}{lrrrr}
\toprule
Dataset & $N$ & $w_{\rm align}^{.85}$ & 68\% bounds & Reach (\%)\\
\midrule
Fashion-MNIST & 1,000 & 24 & $[24,32]$ & 100\\
 & 2,500 & 64 & $[32,64]$ & 100\\
 & 10,000 & NR & $[\mathrm{NR},\mathrm{NR}]$ & 1.0\\
\midrule
Covertype & 1,000 & 32 & $[32,32]$ & 100\\
 & 2,500 & 32 & $[32,32]$ & 100\\
 & 5,000 & 64 & $[64,128]$ & 100\\
 & 10,000 & 128 & $[128,256]$ & 100\\
 & 20,000 & 128 & $[128,256]$ & 100\\
\bottomrule
\end{tabular}
\end{table}

Table~\ref{tab:size-threshold-uncertainty} quantifies discrete-grid
uncertainty (degenerate intervals such as $[32,32]$ reflect grid spacing,
and Fashion-MNIST at $N=10,000$ retains its 1.0\% reach probability
unconditionally). Separating sample size cleanly from parametrization,
optimization, and score reliability remains work for controlled
fixed-update sweeps.

\paragraph{Size-dependent recipe.}
Across increasing training sizes, the Covertype ResMLP sweep uses
60, 100, 60, 60, and 60 candidates; base widths 64, 64, 128, 128, and
256; batch sizes 50, 50, 50, 200, and 100; learning rates .0005, .002,
.002, .003, and .003; and weight decays 2.2, 1.2, .8, .8, and .4.
Fashion-MNIST uses base widths 32, 64, and 128; batch sizes 50, 50, and
100; learning rates .008, .004, and .004; and weight decay .1 at all
three sizes over 80 epochs. Both sweeps reuse the primary runs at
$N=2,500$. On Fashion-MNIST, the seed counts per candidate at widths
6--16, 24--64, and 128--1024 are $(20,12,10)$ for $N=1,000$ and
$(16,10,8)$ for $N=10,000$. Covertype uses $(14,12,10,8)$ seeds at
widths 6--8, 10--16, 24--32, and 64--1024 for $N=1,000$, $5,000$,
and $10,000$. At $N=20,000$ it uses $(12,10,8,6)$ at widths 6--8,
10--32, 64--256, and 512--1024. At fixed epoch count, the number of
gradient updates therefore depends on $N$ and batch size.

\end{document}